\documentclass{article} 
\usepackage{iclr2027_conference,times}

\usepackage{amsmath,amsfonts,bm}

\def\eqref#1{equation~\ref{#1}}

\def\1{\bm{1}}

\DeclareMathAlphabet{\mathsfit}{\encodingdefault}{\sfdefault}{m}{sl}
\SetMathAlphabet{\mathsfit}{bold}{\encodingdefault}{\sfdefault}{bx}{n}

\usepackage{wrapfig}
\usepackage{hyperref}
\usepackage{url}
\usepackage{algorithm}
\usepackage{algpseudocode}
\usepackage{microtype}
\usepackage{graphicx}
\usepackage{subcaption}
\usepackage{booktabs}
\usepackage{enumitem}
\usepackage{hyperref}
\usepackage{subcaption}
\usepackage{amsmath}
\usepackage{mathtools}
\usepackage{amsthm}
\usepackage{multirow}
\usepackage{makecell}
\usepackage{amsthm}
\usepackage{graphicx}
\usepackage{textcomp}
\usepackage{xcolor}
\usepackage{booktabs}
\usepackage{float}
\usepackage{amssymb}

\theoremstyle{plain}

\theoremstyle{definition}

\theoremstyle{remark}

\title{DIFFSCHED: Closed-Loop Semantic Computation Scheduling
for Efficient Compositional Text-to-Image Generation
}

\author{Hongze Liu$^{1}$ \quad Zhiyuan Zhang \quad Yan Wu$^{1}$ \quad Mengru Wang$^{1}$
 \quad Jiong Lou$^{1}$ \quad Chentao Wu$^{1}$ \quad Jie Li$^{2}$ \\
$^{1}$Shanghai Jiao Tong University \quad
$^{2}$Department of Computer Science, Shanghai Jiao Tong University}

\iclrfinalcopy
\begin{document}

\maketitle

\begin{abstract}
Text-to-image diffusion models still struggle with prompts that combine
multiple objects, attributes, counts, and relations. Regional control can
improve compositional accuracy, but fixed schedules may waste computation on
resolved requirements while providing insufficient intervention for difficult
ones. We propose \textbf{DIFFSCHED}, a closed-loop scheduling framework that
adapts regional computation and semantic review during generation. Before
sampling, role-specialized agents decompose the prompt into objects, relations,
spatial regions, and an initial generation plan. During sampling, a lightweight
trigger tracks the magnitude and recent trend of disagreement between regional
and global denoising predictions. At eligible checkpoints, a low trigger score
stops the current regional interventions without invoking semantic review;
otherwise, a Review Agent diagnoses unresolved requirements and the Scheduler
updates the next intervention interval. The residual guides execution rather
than certifying semantic correctness, while high-risk requirements retain
mandatory checks. In a controlled 50-prompt GenEval~2 study, \textbf{DIFFSCHED}
improves the quality--compute operating point relative to matched internal
scheduling policies and reduces reviewer workload relative to reviewing every
candidate checkpoint. Results on T2I-CompBench++ are mixed across categories,
and the controller's end-to-end overhead remains substantial. We therefore
interpret the method as a mechanism for jointly scheduling regional
computation and semantic observation, rather than as a universal acceleration
or semantic correctness guarantee.
\end{abstract}

\section{Introduction}
\label{sec:introduction}

\begin{wrapfigure}{r}{0.36\columnwidth}
    \vspace{-1\baselineskip}
\setlength{\abovecaptionskip}{1pt}
\setlength{\belowcaptionskip}{-8pt}
    \centering
    \includegraphics[width=\linewidth]{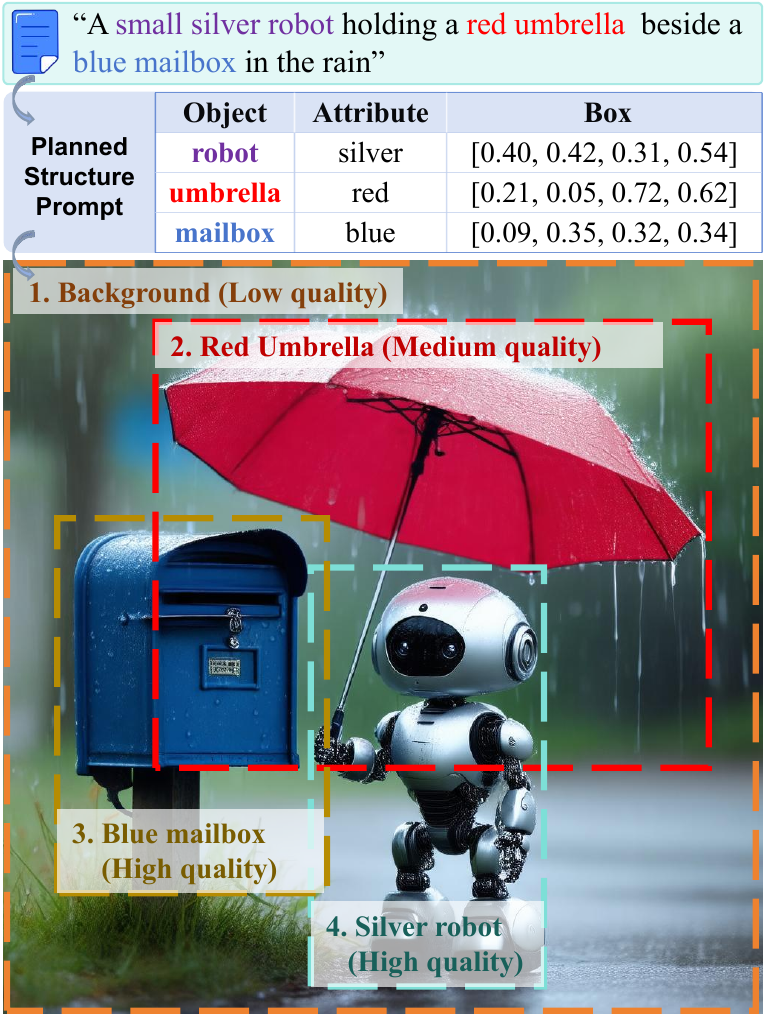}
\caption{Compositional requirements require different amounts of computation.}
    \label{fig:display}
\end{wrapfigure}

Text-to-image diffusion models produce convincing images, yet complex prompts
still expose failures in object presence, attribute binding, counting, and
relations. A realistic image can omit a requested object or reverse its
position relative to another. TIFA and T2I-CompBench++ document these
compositional errors~\citep{hu2023tifa,huang2025t2icompbenchpp}, while
GenEval~2 expands primitive coverage and compositional difficulty and
highlights the need to audit evaluation as generators
improve~\citep{kamath2025geneval2}. Stronger global conditioning alone does
not determine which requirement needs further attention during sampling.
Compositional generation also requires deciding where additional computation
is useful and when it can stop.

Existing methods introduce structure through attention
control~\citep{feng2023structured,chefer2023attend}, spatial
constraints~\citep{li2023gligen,xie2023boxdiff}, and regional
conditioning~\citep{bartal2023multidiffusion,yang2024rpg}. MCCD uses
role-specialized agents to parse scenes before hierarchical compositional
diffusion~\citep{li2025mccd}; more recently, coDrawAgents combines
priority-based object grouping with visually grounded planning and layout
checking~\citep{li2026codrawagents}. These approaches improve \emph{what}
and \emph{where} to generate, but additional control has a cost. As illustrated
in Fig.~\ref{fig:display}, not every pixel needs equally detailed rendering
to satisfy a prompt: a smooth background may need little refinement, while a
small object carrying a requested attribute or relation may need sustained
intervention. Under a fixed regional schedule, resolved requirements can continue consuming
computation while difficult relations receive insufficient intervention;
allocation therefore needs to follow generation progress, not only the initial
layout. The objective is not to lower overall image quality, but to avoid
spending equal effort on requirements with different refinement needs.

Recent acceleration methods support this non-uniform view. DeepCache reuses
intermediate features~\citep{ma2024deepcache}; RAS selectively updates
regions~\citep{liu2026ras}; and RALU reserves higher-resolution processing
for artifact-prone regions~\citep{jeong2026ralu}. SDiT schedules regional
updates from spatial complexity~\citep{lin2026sdit}, while HSA assigns
different denoising durations to video tokens~\citep{chu2026hsa}. However,
spatial complexity or model activity does not establish whether a particular
prompt requirement is satisfied. Conversely, semantic feedback can guide
correction: PromptLoop learns step-wise prompt refinement from latent
feedback~\citep{lee2026promptloop}, and Inference Intervention revisits
earlier diffusion states after detecting structural
errors~\citep{guo2025intervention}. These directions suggest complementary
roles for inexpensive execution signals and more costly semantic diagnosis,
rather than treating either as a complete scheduling criterion. Computation scheduling also offers a promising basis for future multi-device
collaboration. Patch-level, heterogeneous, and topology-aware parallel
inference already distribute diffusion workloads across
GPUs~\citep{fang2025pipefusion,liang2025stadi,yang2026swiftfusion}.
Requirement-level schedules could additionally expose which regional actions
and reviews deserve resources, allowing future systems to match semantic
needs to device capacity while accounting for dependencies and communication.
This prospect motivates making the allocation explicit, without assuming that
regional branches are independent. The immediate question is therefore:
\emph{which regional interventions should continue, and when is semantic
review worth invoking?}

We address this question with \textbf{DIFFSCHED}, a closed-loop semantic
computation scheduler. Before sampling, role-specialized agents decompose the
prompt into objects, relations, spatial supports, and an initial regional
plan. During sampling, a global branch and selected regional branches share
the current latent state. A lightweight trigger measures normalized disagreement between
their predictions inside each regional support. At eligible checkpoints, a
sufficiently low score stops the current regional interventions and bypasses
review. Otherwise, the Review Agent inspects an intermediate preview and
returns requirement-level diagnoses. The Scheduler uses these diagnoses to
continue, strengthen, change, or roll back an intervention for the next
execution interval. A low residual is not a semantic correctness judgment;
high-risk requirements retain mandatory checks. This separates the value of
continuing an action from the need to diagnose what remains wrong. The
distinction from
complexity-based acceleration or prompt refinement is the joint scheduling of
requirement-level intervention and the semantic observations used to revise
it. Both regional computation and review frequency respond to the evolving
generation rather than a fixed schedule.

We evaluate \textbf{DIFFSCHED} on GenEval~2 and T2I-CompBench++, measuring
compositional faithfulness, denoiser evaluations, diffusion GPU time, review
workload, and complete prompt-to-image latency. Component and scheduling
ablations examine the value of planning, feedback, and selective triggering
under their actual execution costs; sensitivity studies vary the trigger
threshold and semantic-agent backbone. The related source is in \url{https://anonymous.4open.science/r/DIFFSCHED-E1BB/}. Our contributions are threefold:
\begin{itemize}[
    leftmargin=*,
    itemsep=1pt,
    parsep=0pt,
    topsep=1pt,
    partopsep=0pt
]
    \item We formulate compositional generation as \emph{semantic computation
    scheduling}, assigning regional actions and computation to explicit
    objects and relations according to evolving intervention needs.

    \item We introduce a lightweight regional-control residual trigger for
    stopping low-value continuation and avoiding unnecessary semantic review,
    while retaining mandatory checks. Our analysis characterizes its local
    decisions under diminishing returns and valid upper calibration.

    \item We develop a closed-loop scheduler that translates agent diagnoses
    into subsequent regional actions and evaluate its quality--cost trade-off
    through end-to-end accounting, component and scheduling ablations, trigger
    sensitivity, and controller robustness.
\end{itemize}

\section{Background and Related Work}
\label{sec:background}
\vspace{-3pt}
\textbf{Compositional Control in Diffusion Models.}
\label{sec:bg_composition}
Compositional diffusion methods use attention control, spatial grounding, and
regional conditioning. Structured Diffusion and Attend-and-Excite improve
concept coverage and binding~\citep{feng2023structured,chefer2023attend},
while ISAC stabilizes instance layouts before binding their
semantics~\citep{jo2025isac}. GLIGEN and BoxDiff impose spatial
constraints~\citep{li2023gligen,xie2023boxdiff}; MultiDiffusion fuses diffusion
paths under shared spatial constraints~\citep{bartal2023multidiffusion}.
RPG decomposes prompts into regional tasks~\citep{yang2024rpg}, and MCCD uses
specialized agents to extract scene elements before hierarchical
compositional diffusion~\citep{li2025mccd}. These methods differ in how they
obtain conditions and regions, but additional regional predictions incur
computation. A relation may require joint control of several objects, so
counting object boxes alone does not characterize the amount of regional work.
For semantic groups $\mathcal U=\{u_1,\ldots,u_M\}$ and active
iteration sets $W_m$, a simple accounting proxy is
\vspace{-3pt}
\begin{equation}
\setlength\belowdisplayskip{4pt}
    C_{\mathrm{diff}}
    \approx
    T\bar c_D
    +
    \bar c_D\sum_{m=1}^{M}|W_m|,
    \label{eq:bg_region_cost}
\end{equation}
where $T$ is the number of global steps and $\bar c_D$ the average evaluation
cost. The expression separates global work from the additional evaluations
assigned to each group. It is not a latency model: batching, resolution, and
implementation affect execution time. \textbf{DIFFSCHED} schedules these
additional evaluations rather than replacing the regional controller.\\
\textbf{Adaptive Computation in Diffusion Inference.}
\label{sec:bg_adaptive}
DeepCache reuses features across denoising steps~\citep{ma2024deepcache}; RAS
updates selected regions while reusing cached predictions
elsewhere~\citep{liu2026ras}; and RALU selectively upsamples artifact-prone
regions~\citep{jeong2026ralu}. SDiT combines region clustering,
complexity-driven scheduling, and boundary refinement~\citep{lin2026sdit}.
For video generation, HSA assigns token-specific step counts from velocity
dynamics while maintaining global context through cached attention
states~\citep{chu2026hsa}. These approaches exploit unequal refinement needs
without assigning equal refinement effort everywhere.
Model activity and regional complexity, however, are not explicit tests of
whether an attribute, count, or relation requested by the prompt has been
satisfied.
Distributed inference addresses a complementary constraint: PipeFusion
pipelines patches and model layers~\citep{fang2025pipefusion}, STADI balances
step--patch workloads across heterogeneous GPUs~\citep{liang2025stadi}, and
SwiftFusion optimizes topology-aware sequence
parallelism~\citep{yang2026swiftfusion}. Such methods manage execution and
communication; requirement-level scheduling instead decides which semantic
interventions remain useful. Combining these decisions with device placement
is a potential extension, not a distributed capability evaluated here.\\
\textbf{Feedback-Guided and Agentic Generation.}
\label{sec:bg_feedback}
Feedback can revise conditions, layouts, or generation actions. RPG supports
iterative generation and editing~\citep{yang2024rpg}; coDrawAgents checks
layouts against the evolving canvas~\citep{li2026codrawagents}; and
T2I-Copilot evaluates outputs to guide regeneration~\citep{chen2025t2icopilot}.
Within sampling, Inference Intervention detects structural errors and can
resume from an earlier latent~\citep{guo2025intervention}, while PromptLoop
trains a multimodal prompt-refinement policy with reinforcement learning on
intermediate feedback~\citep{lee2026promptloop}. A frozen image generator
therefore does not imply a training-free controller: PromptLoop learns the
refinement policy rather than generator weights. These methods establish the
value of semantic feedback, but acquiring it adds decoding and reasoning
cost beyond regional denoising. We retain the additive accounting
\vspace{-3pt}
\begin{equation}
\setlength\belowdisplayskip{4pt}
    C_{\mathrm{e2e}}
    =
    C_{\mathrm{diff}}
    +
    C_{\mathrm{review}}
    +
    C_{\mathrm{aux}},
    \label{eq:bg_e2e_cost}
\end{equation}
where $C_{\mathrm{review}}$ covers semantic inspection and $C_{\mathrm{aux}}$
covers planning, preview decoding, scheduling, and related overhead. This is
work accounting, not elapsed latency; end-to-end time is measured separately
to account for overlapping operations. \textbf{DIFFSCHED} jointly schedules
regional interventions and the semantic observations used to revise them,
rather than invoking feedback at every candidate checkpoint. The trigger and
receding-horizon update are introduced in Sec.~\ref{sec:method}; additional
related work appears in Appendix~\ref{sec:related_work}.

\section{Methodology}
\label{sec:method}

\begin{figure}[t]
\setlength{\abovecaptionskip}{0cm}
\setlength{\belowcaptionskip}{-0.3cm}
    \centering
    \includegraphics[width=\linewidth]{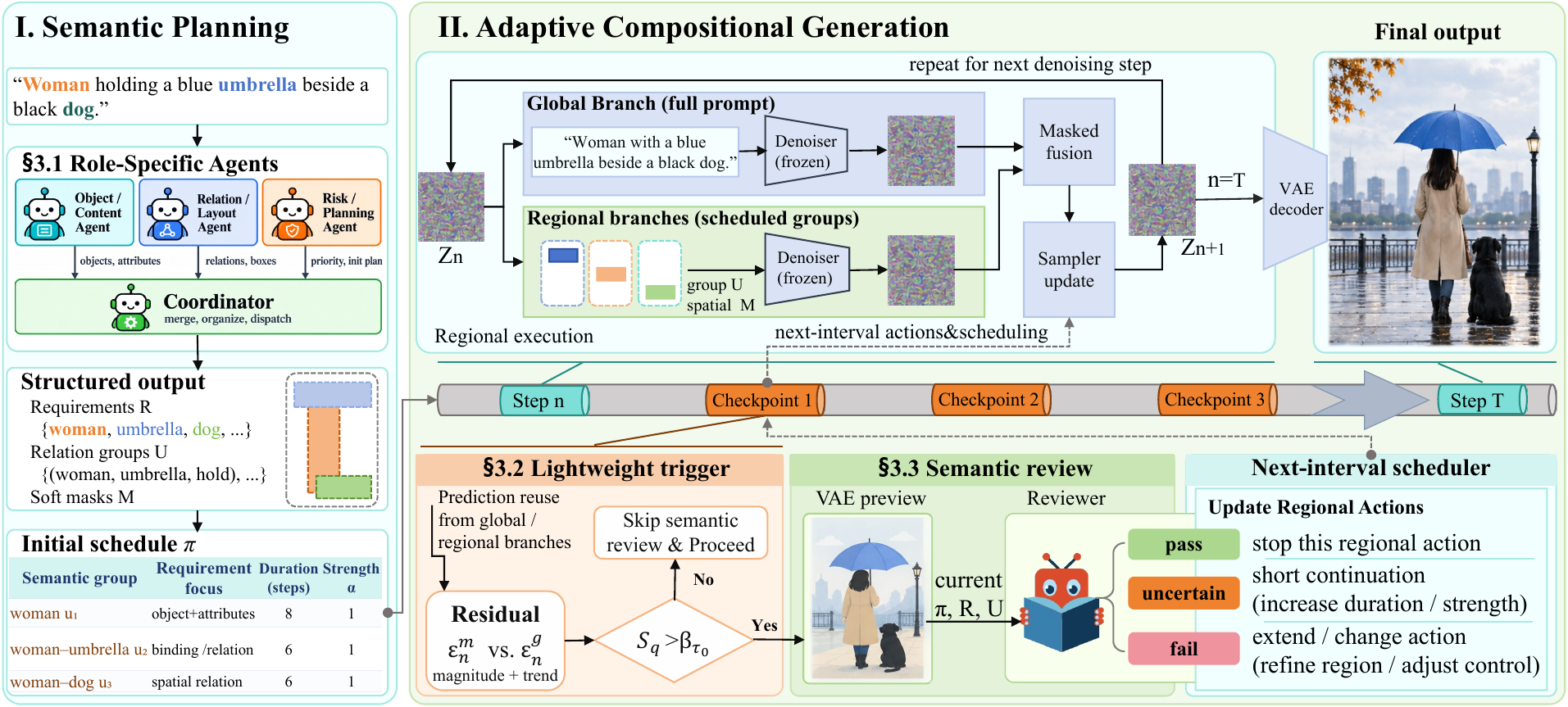}
    \caption{
    Overview of \textbf{DIFFSCHED}. Stage~I converts the prompt into semantic
    requirements, spatial supports, and an initial regional schedule.
    Stage~II runs one global diffusion trajectory with scheduled regional
    branches. At each checkpoint, a lightweight residual gate either stops
    low-value regional continuation or requests semantic review; the diagnosis
    updates only the next interval.
    }
    \label{fig:workflow}
\end{figure}

\textbf{Overview.}
Given a prompt $p$, \textbf{DIFFSCHED} augments a pretrained latent
text-to-image diffusion model~\citep{rombach2022ldm} with requirement-level
computation scheduling. Let $z_n$ be the latent at denoising iteration $n$,
$t_n$ its noise level, and $c_p$ the full-prompt condition. The backbone
produces the global prediction
$\epsilon_n^{\mathrm g}=\epsilon_\theta(z_n,t_n,c_p)$ and otherwise follows
its original sampler. DIFFSCHED leaves this global trajectory unchanged and
schedules only the additional compositional controls around it. Stage~I uses
role-specialized agents to extract explicit requirements, semantic groups,
spatial supports, and an initial plan. Stage~II executes that plan over short
intervals, using a cheap diffusion-side residual to decide whether the current
regional intervention should continue. Semantic review is invoked only when
the residual remains high or when a checkpoint is marked mandatory, after
which the next interval is rescheduled.\\
For interval $\mathcal I_q$, we write the generation plan as
\vspace{-3pt}
\begin{equation}
\setlength\belowdisplayskip{4pt}
    \Pi_q=\{a_\ell\}_{\ell=1}^{L_q},
    \qquad
    a_\ell=(\tau_\ell,u_\ell,W_\ell,\lambda_\ell),
    \label{eq:action_schedule}
\end{equation}
where $\tau_\ell$ is the generation action, $u_\ell$ its semantic target,
$W_\ell$ its execution interval, and $\lambda_\ell\geq0$ its control strength
when applicable. Regional denoising and spatial control are the main actions;
late local refinement and rollback are optional corrective actions. Semantic
review is not part of $\Pi_q$ itself, but an observation used to decide the
next plan. Let $\mathcal C=\{c_0,\ldots,c_Q\}$ be the ordered checkpoints,
with $c_0=0$ and $c_Q=T$, and define
$\mathcal I_q=[c_q,c_{q+1})$ for $q=0,\ldots,Q-1$. The initial plan $\Pi_0$
is executed on $\mathcal I_0$; at each later checkpoint $c_q$, DIFFSCHED
decides the regional allocation for $\mathcal I_q$. No regional allocation
extends beyond the next checkpoint without being reconsidered.

\subsection{Stage I: Semantic Structuring and Initial Scheduling}
\label{sec:stage1}

Following agent-assisted scene decomposition in compositional
generation~\citep{yang2024rpg,li2025mccd}, DIFFSCHED uses role-specialized
agents for content, relation/layout, and risk/planning analysis. These roles
may share the same underlying multimodal model; their specialization comes
from different instructions and structured outputs rather than separately
trained networks. A Coordinator merges the outputs into a scene graph
$\mathcal G=(V,E)$, where each node
$v_i=(o_i,\mathcal A_i,b_i)$ records an object, its requested attributes,
and an approximate spatial region, and each edge
$e_{ij}=(v_i,v_j,\rho_{ij})$ records a spatial, depth, or interaction
relation. The corresponding statements form the requirement set
$\mathcal R=\{r_1,\ldots,r_N\}$ used by the Review Agent later in sampling.\\
Requirements that should be handled together are collected into semantic
groups $\mathcal U=\{u_1,\ldots,u_M\}$. Relational requirements remain joint
rather than being reduced to independent object boxes. For example,
``a woman holding a blue umbrella next to a black dog'' yields a
woman--umbrella group and a woman--dog group. Each group receives a textual
condition $c_m$ and a soft latent-space support
$M_m\in[0,1]^{H\times W}$ obtained from the enclosing region of its member
entities with a small context margin, while the full prompt remains active
globally. The planning agent then assigns each group a coarse intervention
level
$\kappa_m\in\{\texttt{low},\texttt{medium},\texttt{high}\}$
and an observability phase indicating when the requirement should become
visually judgeable. Regional step allocation is drawn from
\vspace{-3pt}
\begin{equation}
\setlength\belowdisplayskip{4pt}
    \mathcal K=\{0,K_{\mathrm s},K_{\mathrm m},K_{\mathrm l}\}.
\end{equation}
Low-risk requirements may begin without a regional branch, whereas small
objects, difficult bindings, and interaction relations can receive longer
initial windows. Stage~I also proposes candidate spatial controls and marks
mandatory checkpoints for requirements whose correctness should not be
inferred from diffusion-side signals alone. These allocations form $\Pi_0$
and remain provisional: after sampling begins, every continuing regional
action is reconsidered at the next checkpoint.

\subsection{Stage II-A: Regional Execution and Lightweight Triggering}
\label{sec:stage2_gate}

On each interval $\mathcal I_q$, the global branch remains active while only
the semantic groups selected by $\Pi_q$ receive additional regional
computation. Let $\mathcal A_n$ denote the groups active at iteration $n$.
For each $u_m\in\mathcal A_n$, the same frozen backbone produces
$\epsilon_n^m=\epsilon_\theta(z_n,t_n,c_m)$. We fuse these regional
predictions with the global prediction using soft masks, following regional
compositional diffusion~\citep{bartal2023multidiffusion,li2025mccd}:
\vspace{-3pt}
\begin{equation}
\setlength\belowdisplayskip{4pt}
\begin{aligned}
    \omega_{m,n}
    =
    \frac{\lambda_m(n)M_m}
         {1+\sum_{j\in\mathcal A_n}\lambda_j(n)M_j},\quad
    \widetilde{\epsilon}_n
    =
    \epsilon_n^{\mathrm g}
    +
    \sum_{m\in\mathcal A_n}
    \omega_{m,n}\odot
    \bigl(\epsilon_n^m-\epsilon_n^{\mathrm g}\bigr).
\end{aligned}
\label{eq:regional_fusion}
\end{equation}
The original sampler advances $z_n$ using $\widetilde{\epsilon}_n$. When
needed, the planned boxes or masks can also drive a training-free spatial
controller such as BoxDiff~\citep{xie2023boxdiff}.\\
\textbf{Regional-control residual.}
DIFFSCHED does not call the Review Agent at every checkpoint. While a regional
branch is active, it measures the normalized disagreement between the regional
and global predictions inside the target support,
\vspace{-3pt}
\begin{equation}
\setlength\belowdisplayskip{4pt}
    r_{m,n}
    =
    \frac{
        \left\|M_m\odot
        (\epsilon_n^m-\epsilon_n^{\mathrm g})\right\|_2
    }{
        \left\|M_m\odot\epsilon_n^{\mathrm g}\right\|_2+\varepsilon
    }.
    \label{eq:control_residual}
\end{equation}
Both predictions are already available during regional execution, so
Eq.~\ref{eq:control_residual} adds no denoiser evaluation. We exclude the
fusion weight $\omega_{m,n}$ because a smaller control strength would
otherwise reduce the score mechanically even when the underlying
regional/global disagreement remains large. The residual is therefore an
execution signal, not a semantic correctness score: it indicates whether the
regional branch is still producing a meaningfully different prediction, but
not whether the prompt requirement has been satisfied. This use of internal
diffusion dynamics is related to region-adaptive
sampling~\citep{liu2026ras}, but here the signal controls requirement-level
regional continuation and the need for semantic review.\\
For each group whose current action reaches checkpoint $c_q$ ($q\geq1$), we
summarize the $h$ most recent active iterations before the checkpoint by the
mean residual $\bar r_{m,q}$ and normalized recent increase
$\delta r_{m,q}$. The group and checkpoint scores are
\vspace{-3pt}
\begin{equation}
\setlength\belowdisplayskip{4pt}
    s_{m,q}
    =
    \bar r_{m,q}
    +
    \gamma[\delta r_{m,q}]_+,
    \qquad
    s_q=\max_{m\in\mathcal A_q}s_{m,q},
    \label{eq:joint_trigger_score}
\end{equation}
where $\gamma\geq0$ controls the trend term and $\mathcal A_q$ denotes the
regional actions reaching $c_q$. We use
$\tau_\beta=\beta\tau_0$, with $\tau_0$ calibrated on held-out prompts and
$\beta=1$ by default. At a gate-eligible checkpoint,
$s_q\leq\tau_\beta$ stops the current regional actions from continuing into
$\mathcal I_q$ and skips semantic review; $s_q>\tau_\beta$ routes the state
to the Review Agent. Mandatory checkpoints bypass the gate. The rule is
deliberately one-sided: a low residual can support stopping the current
intervention, but it does not by itself establish semantic correctness.

\subsection{Stage II-B: Semantic Review and Receding-Horizon Rescheduling}
\label{sec:stage2_review}

When review is requested at checkpoint $c_q$, DIFFSCHED caches the noisy
latent $z_{c_q}$, forms the sampler's current clean-latent estimate
$\widehat z_0^{(q)}$, and decodes
$\widehat x_q=\mathcal D(\widehat z_0^{(q)})$ with the pretrained VAE.
The preview is used only for observation; unless rollback is selected,
sampling continues from the cached diffusion latent rather than from a VAE
re-encoding. Intermediate diffusion states have similarly been used to guide
later generation decisions in prior
work~\citep{lee2026promptloop,guo2025intervention}.\\
The \textbf{Review Agent (Reviewer)} compares $\widehat x_q$ with the subset
of $\mathcal R$ that should be observable at the current phase and returns
\begin{equation}
    y_j^{(q)}
    \in
    \{\texttt{pass},\texttt{uncertain},\texttt{fail}\},
\end{equation}
together with confidence, affected semantic group, and failure type. The
Reviewer diagnoses the state but does not choose the generation action. The
Scheduler combines the diagnosis $Y_q$, the previous plan $\Pi_{q-1}$, and
residual statistics $R_q$ to construct the plan for the next interval. A
confident \texttt{pass} removes further regional allocation for that
requirement; \texttt{uncertain} usually keeps a short continuation; and
\texttt{fail} can extend the regional window, increase control strength, or
switch to stronger spatial control or late refinement. If the useful
correction phase has already passed, the Scheduler may restore an earlier
cached latent and resume the full denoising trajectory under revised
controls.\\
For every regional group, the new allocation remains bounded by the next
checkpoint,
\vspace{-3pt}
\begin{equation}
\setlength\belowdisplayskip{4pt}
  W_{m,q}\subseteq\mathcal I_q,
    \qquad
    |W_{m,q}|=K_{m,q},
    \qquad
    K_{m,q}\in\mathcal K,
    \label{eq:interval_schedule}
\end{equation}
and, when review is used,
\begin{equation}
    \Pi_q
    =
    \operatorname{Schedule}
    (\mathcal S,\Pi_{q-1},Y_q,R_q),
    \qquad q\geq1.
    \label{eq:reschedule}
\end{equation}
The resulting plan is executed only on $\mathcal I_q$ and is reconsidered at
$c_{q+1}$. This receding-horizon loop keeps the two forms of feedback
separate: the residual handles routine continuation decisions at low cost,
while the Reviewer is used only when choosing the next action requires
semantic evidence.

\subsection{Theoretical Analysis of Triggered Semantic Scheduling}
\label{sec:theory}

At each checkpoint, the trigger decides whether to continue the current
regional intervention and whether to acquire semantic feedback. We analyze
these decisions through marginal utility and value of information. The
results are conditional on diminishing returns and valid upper calibration;
Appendix~\ref{app:trigger_theory} gives the assumptions, proofs, and the
additional conditions needed for a trajectory-level guarantee.\\
\textbf{Regional stopping and semantic review.}
For an active group $u_m$ at $c_q$, let $U_{m,q}(k)$ be its expected utility
under a fixed continuation rule and fixed other actions, with
$k\in\{0,\ldots,H_q\}$ and $H_q=|\mathcal I_q|$. We optimize
\vspace{-3pt}
\begin{equation}
\setlength\belowdisplayskip{4pt}
    J_{m,q}^{\mathrm D}(k)=U_{m,q}(k)-\lambda_{\mathrm D}k,
    \label{eq:local_objective}
\end{equation}
where $\lambda_{\mathrm D}>0$ prices an evaluation in utility units.
Assume $\Delta U_{m,q}(k)=U_{m,q}(k)-U_{m,q}(k-1)$ is non-increasing.\\
\noindent\textbf{Proposition 1 (Regional stopping rule).}
The largest optimal allocation in this integer relaxation is
\vspace{-3pt}
\begin{equation}
\setlength\belowdisplayskip{4pt}
    K_{m,q}^{*}
    =
    \max\!\left(
        \{1\leq k\leq H_q:
        \Delta U_{m,q}(k)\geq\lambda_{\mathrm D}\}
        \cup\{0\}
    \right).
    \label{eq:marginal_stopping}
\end{equation}
If $\Delta U_{m,q}(1)\leq\lambda_{\mathrm D}$, zero is an optimum; it is
unique under strict inequality. At equality, the largest optimizer may be
positive. The zero-allocation conclusion also holds on the implemented grid
$\mathcal K\cap\{0,\ldots,H_q\}$, which contains zero.

Let $x_q$ denote information available before review, $Y_q$ the Reviewer
observation, and $\mathfrak A_q$ a finite, nonempty set of admissible schedules.
For each $a$, $Q_q(a;x_q,Y_q)$ is its conditional expected downstream utility,
net of action costs but excluding the current review cost. The gross value of
review is
\vspace{-3pt}
\begin{equation}
\setlength\belowdisplayskip{4pt}
\mathcal I_q(x_q)
=
\mathbb E_{Y_q\mid x_q}
\!\left[\max_{a\in\mathfrak A_q}Q_q(a;x_q,Y_q)\right]
-
\max_{a\in\mathfrak A_q}
\mathbb E_{Y_q\mid x_q}
\!\left[Q_q(a;x_q,Y_q)\right].
\label{eq:review_voi}
\end{equation}
\noindent\textbf{Proposition 2 (Review acquisition rule).}
For integrable action values, $\mathcal I_q(x_q)\geq0$.
Optimal review-conditioned action selection is strictly preferable to optimal
no-review selection exactly when $\mathcal I_q(x_q)>\lambda_{\mathrm R}$,
where $\lambda_{\mathrm R}>0$ is the acquisition cost in the same utility
units. Equality permits either decision; the rule does not assert that an
approximate Reviewer--Scheduler attains either optimum.\\
\textbf{Dual calibration.}
At a gate-eligible checkpoint with valid scores for a nonempty active set,
let $s_q=\max_{m\in\mathcal A_q}s_{m,q}$. Assume non-decreasing upper
envelopes satisfy
$\Delta U_{m,q}(1)\leq\phi_{\mathrm D}(s_{m,q})+\varepsilon_{\mathrm D}$
and $\mathcal I_q(x_q)\leq\phi_{\mathrm R}(s_q)+\varepsilon_{\mathrm R}$.
On a finite nonnegative calibration grid $\mathcal T$, define
\vspace{-3pt}
\begin{equation}
\setlength\belowdisplayskip{4pt}
\begin{aligned}
\tau_j=\max\{s\in\mathcal T:
\phi_j(s)+\varepsilon_j\leq\lambda_j\},
\quad j\in\{\mathrm D,\mathrm R\},\quad
\tau_0=\min(\tau_{\mathrm D},\tau_{\mathrm R}).
\end{aligned}
\label{eq:dual_threshold}
\end{equation}
The feasible sets must be nonempty; otherwise no certified bypass is
available. Selecting feasible grid points avoids an unattained supremum.
Fitting envelopes on held-out data alone does not establish their validity at
every future checkpoint.\\
\noindent\textbf{Theorem 1 (Dual-certificate trigger).}
Under the preceding diminishing-return and calibration assumptions,
$s_q\leq\tau_0$ implies that (i) zero additional evaluations are optimal for
each modeled regional objective, and (ii)
$\mathcal I_q(x_q)-\lambda_{\mathrm R}\leq0$.
The result certifies the two local comparisons, not semantic correctness or
optimality of the entire scheduler. Joint stopping requires the action-value
consistency condition in Appendix~\ref{app:trigger_theory}; a high score has
no converse guarantee and is routed to semantic inspection.\\
\noindent\textbf{Corollary 1 (Expected review saving).}
For a fixed candidate-checkpoint protocol with $N_{\mathrm{mandatory}}$
mandatory reviews and gate-eligible set $\mathcal C_{\mathrm{gate}}$,
\vspace{-3pt}
\begin{equation}
\setlength\belowdisplayskip{4pt}
\mathbb E[N_{\mathrm{rev}}]
=
N_{\mathrm{mandatory}}
+
\sum_{q\in\mathcal C_{\mathrm{gate}}}\Pr(s_q>\tau_0).
\label{eq:review_count}
\end{equation}
Relative to reviewing every checkpoint in the same protocol, the expected
number skipped is
$\sum_{q\in\mathcal C_{\mathrm{gate}}}\Pr(s_q\leq\tau_0)$.
No independence between checkpoints is required.

\noindent\textbf{Corollary 2 (Threshold scaling).}
For $\tau_\beta=\beta\tau_0$ and $0<\beta\leq1$, every certified bypass
remains within the default certified region. On a common replayed sequence of
scores and mandatory flags, $\beta_1\leq\beta_2$ implies
$N_{\mathrm{rev}}^{\mathrm{replay}}(\beta_2)
\leq N_{\mathrm{rev}}^{\mathrm{replay}}(\beta_1)$, also in expectation.
Fresh closed-loop runs can visit different states, so their total review
counts and latency need not be monotone. For $\beta>1$, additional bypasses
outside the default region are assessed empirically.\\
The local comparisons extend to a finite decision horizon under
Bellman-consistent joint action values and optimal no-review action selection,
as specified in Appendix~\ref{app:trigger_theory}. 


\section{Experiments}
\label{sec:experiments}
\setlength{\abovecaptionskip}{0.1cm}
\setlength{\belowcaptionskip}{-0.3cm}

\begin{figure}[t!]
\setlength{\abovecaptionskip}{0.1cm}
\setlength{\belowcaptionskip}{-0.3cm}
    \centering
    \includegraphics[width=1\textwidth]
    {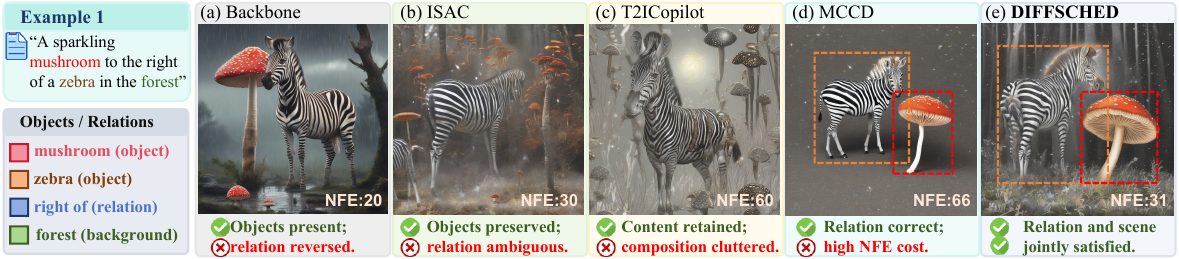}
  \caption{
Qualitative comparison.
\textbf{DIFFSCHED} better preserves the full prompt structure than the baselines while maintaining low NFE cost (More qualitative shown in Appendix~\ref{sec:appendix_experiments}).
}
\label{fig:qualitative_comparison}
\end{figure}

We evaluate \textbf{DIFFSCHED} on GenEval~2~\citep{kamath2025geneval2} and
T2I-CompBench++~\citep{huang2025t2icompbenchpp}. GenEval~2 reports Soft-TIFA
geometric mean (GM) at the prompt level and arithmetic mean (AM) over visual
atoms, while T2I-CompBench++ evaluates 2D spatial, non-spatial, numeracy, and
complex-composition capabilities. We address three questions:
\textbf{RQ1}, whether adaptive semantic scheduling improves the
quality--computation trade-off; \textbf{RQ2}, which components and scheduling
decisions account for the improvement; and \textbf{RQ3}, how the Trigger
threshold and semantic-agent backbone affect this trade-off. Controlled
variants use the same SDXL diffusion backbone, sampler, resolution, global
denoising configuration, and prompt set, with a fixed random seed and 50 test
samples per setting. Results on additional diffusion backbones are reported in
Appendix~\ref{sec:appendix_experiments}. We report diffusion-side computation
separately from semantic-controller overhead, since fewer regional denoiser
evaluations do not necessarily translate into lower end-to-end latency.
All experiments are run on NVIDIA RTX PRO 6000 GPUs.

\subsection{RQ1: Overall Quality--Efficiency Performance}
\label{sec:exp_main}
\label{sec:qualitative}

\begin{table*}[t!]
\centering
\scriptsize
\resizebox{\textwidth}{!}{
\begin{tabular}{lcccccccc}
\toprule
&
\multicolumn{2}{c}{GenEval 2}
& \multicolumn{4}{c}{T2I-CompBench++}
& \multicolumn{2}{c}{Diffusion Compute} \\
\cmidrule(lr){2-3}
\cmidrule(lr){4-7}
\cmidrule(lr){8-9}
Method
& GM $\uparrow$
& AM $\uparrow$
& 2D $\uparrow$
& Non-Spatial $\uparrow$
& Num. $\uparrow$
& Complex $\uparrow$
& NFE $\downarrow$
& GPU-s $\downarrow$ \\
\midrule
Backbone~\citep{podell2024sdxl}
& 9.61
& 49.79
& 0.105
& 0.320
& 0.633
& 0.313
& \textbf{20.00}
& \textbf{2.93} \\
\midrule
\multicolumn{9}{l}{\textit{Heuristic Scheduling}} \\
Region-Size 
& 9.15
& 51.83
& 0.311
& 0.324
& 0.667
& 0.321
& 64.44
& 10.54 \\
Visual-Complexity 
& 9.29
& 52.63
& 0.311
& 0.322
& 0.700
& 0.331
& 85.38
& 13.67 \\
Static-Semantic-Schedule 
& 9.76
& 51.25
& 0.324
& 0.321
& 0.67
& 0.320
& 42.95
& 7.55 \\
\midrule
\multicolumn{9}{l}{\textit{Adaptation-Required}} \\
BiDPO~\citep{liu2026bidpo}
& 8.48
& \textbf{56.70}
& 0.358
& 0.328
& 0.700
& 0.375
& 20.00
& 4.95 \\
OctoT2I~\citep{jiang2026octot2i}
& 13.14
& 57.50
& 0.052
& 0.318
& 0.846
& 0.371
& 148.98
& 41.67 \\
\midrule
\multicolumn{9}{l}{\textit{Training-Free Guidance}} \\
Detail++~\citep{chen2025detailpp}
& 10.89
& 48.80
& 0.056
& 0.307
& 0.808
& 0.258
& 84.94
& 16.28 \\
TexTailor~\citep{li2026textailor}
& 7.59
& 49.94
& 0.051
& 0.327
& 0.692
& 0.343
& 20.00
& 2.77 \\
ISAC~\citep{jo2025isac}
& 7.47
& 48.66
& 0.062
& 0.316
& 0.577
& 0.318
& 30.00
& 17.80 \\
ReFocus~\citep{phung2024refocus}
& 10.08
& 55.41
& 0.154
& 0.325
& 0.885
& 0.326
& 63.00
& 14.38 \\
\midrule
\multicolumn{9}{l}{\textit{Training-Free Agentic Inference}} \\
MCCD~\citep{li2025mccd}
& 7.82
& 51.24
& 0.311
& 0.323
& 0.700
& 0.317
& 139.31
& 20.93 \\
RPG~\citep{yang2024rpg}
& 8.83
& 49.99
& 0.198
& 0.305
& 0.550
& 0.229
& 20.00
& 13.23 \\
T2I-Copilot$^{\dagger}$~\citep{chen2025t2icopilot}
& 3.82
& 41.81
& 0.122
& 0.301
& 0.692
& 0.295
& 59.20
& 8.08 \\
\midrule
\multicolumn{9}{l}{\textit{Component Ablation}} \\
w/o Planning Agent
& 10.32
& 49.08
& 0.103
& 0.320
& 0.567
& 0.311
& 23.16
& 3.73 \\
w/o Review Agent
& 10.03
& 51.11
& 0.303
& 0.321
& 0.633
& 0.327
& 33.66
& 5.46 \\
w/o Trigger
& 10.78
& 52.47
& 0.296
& 0.321
& 0.633
& 0.320
& 40.66
& 6.79 \\
\textbf{DIFFSCHED}
& \textbf{10.71}
& \textbf{53.11}
& 0.310
& 0.320
& 0.667
& 0.326
& \underline{37.52}
& \underline{6.07} \\
\bottomrule
\end{tabular}
}
\caption{
Overall compositional quality and diffusion-side computation.
NFE and GPU-s measure diffusion cost; all internal scheduling and ablation
variants use the same  generation settings.
}
\label{tab:main_quality_efficiency}
\end{table*}

\begin{figure*}[t!]
\setlength{\abovecaptionskip}{0.1cm}
\setlength{\belowcaptionskip}{-0.3cm}
    \centering
    \begin{subfigure}[h]{0.325\textwidth}
        \centering
        \includegraphics[width=\linewidth]{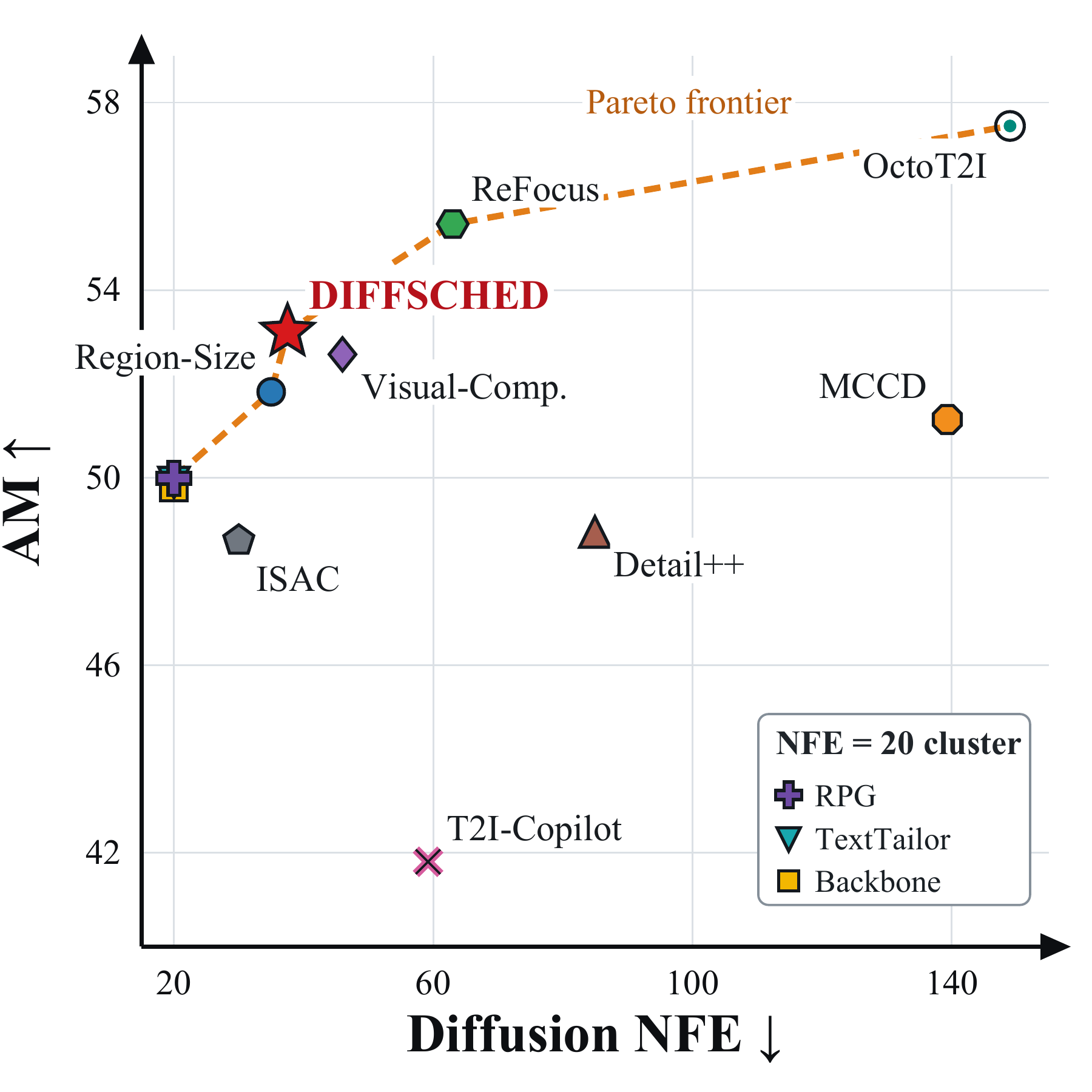}
        \caption{Scheduling quality--cost frontier.}
        \label{fig:exp_pareto}
    \end{subfigure}
    \hfill
    \begin{subfigure}[h]{0.325\textwidth}
        \centering
        \includegraphics[width=\linewidth]{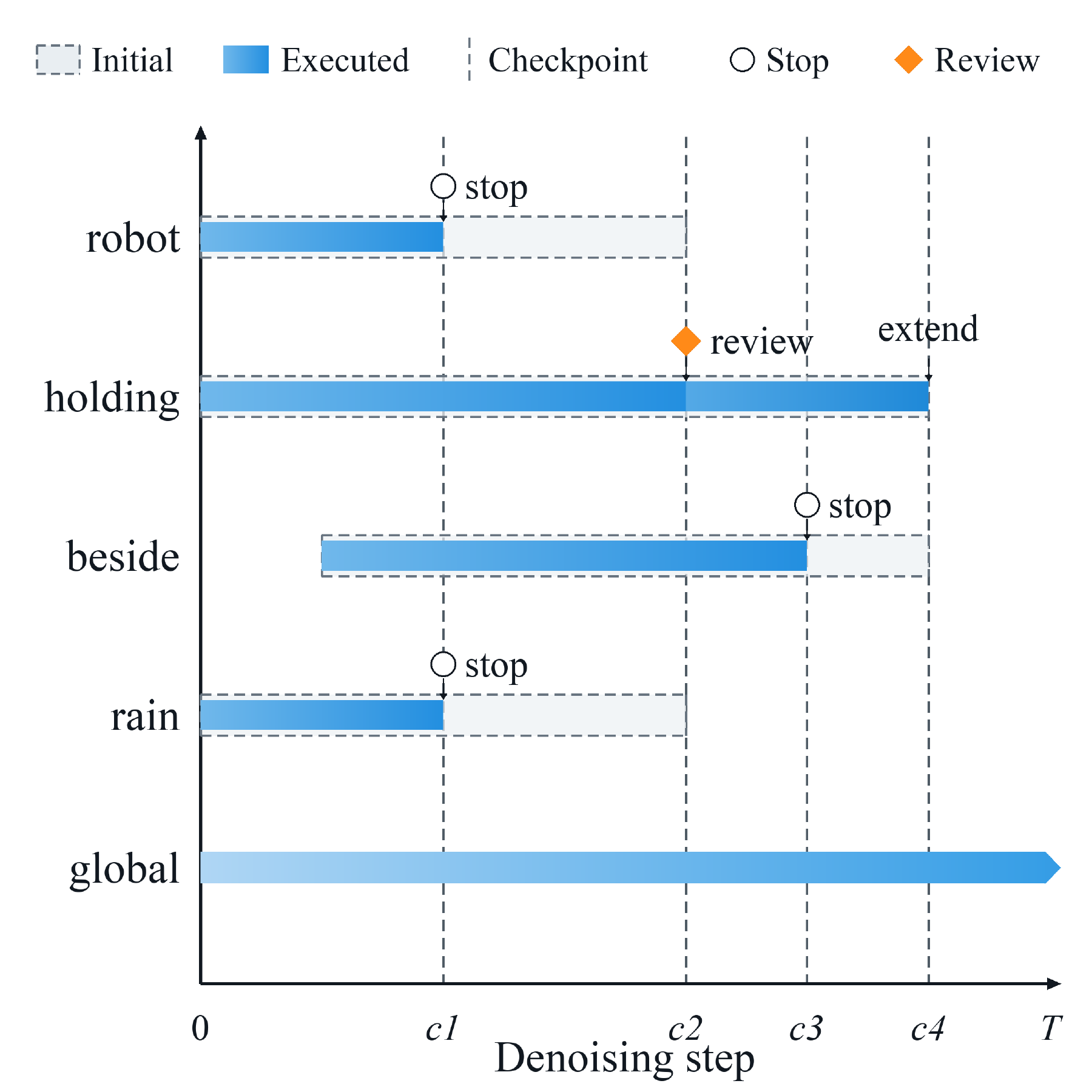}
        \caption{Closed-loop schedule adaptation.}
        \label{fig:exp_schedule}
    \end{subfigure}
    \hfill
    \begin{subfigure}[h]{0.325\textwidth}
        \centering
        \includegraphics[width=\linewidth]{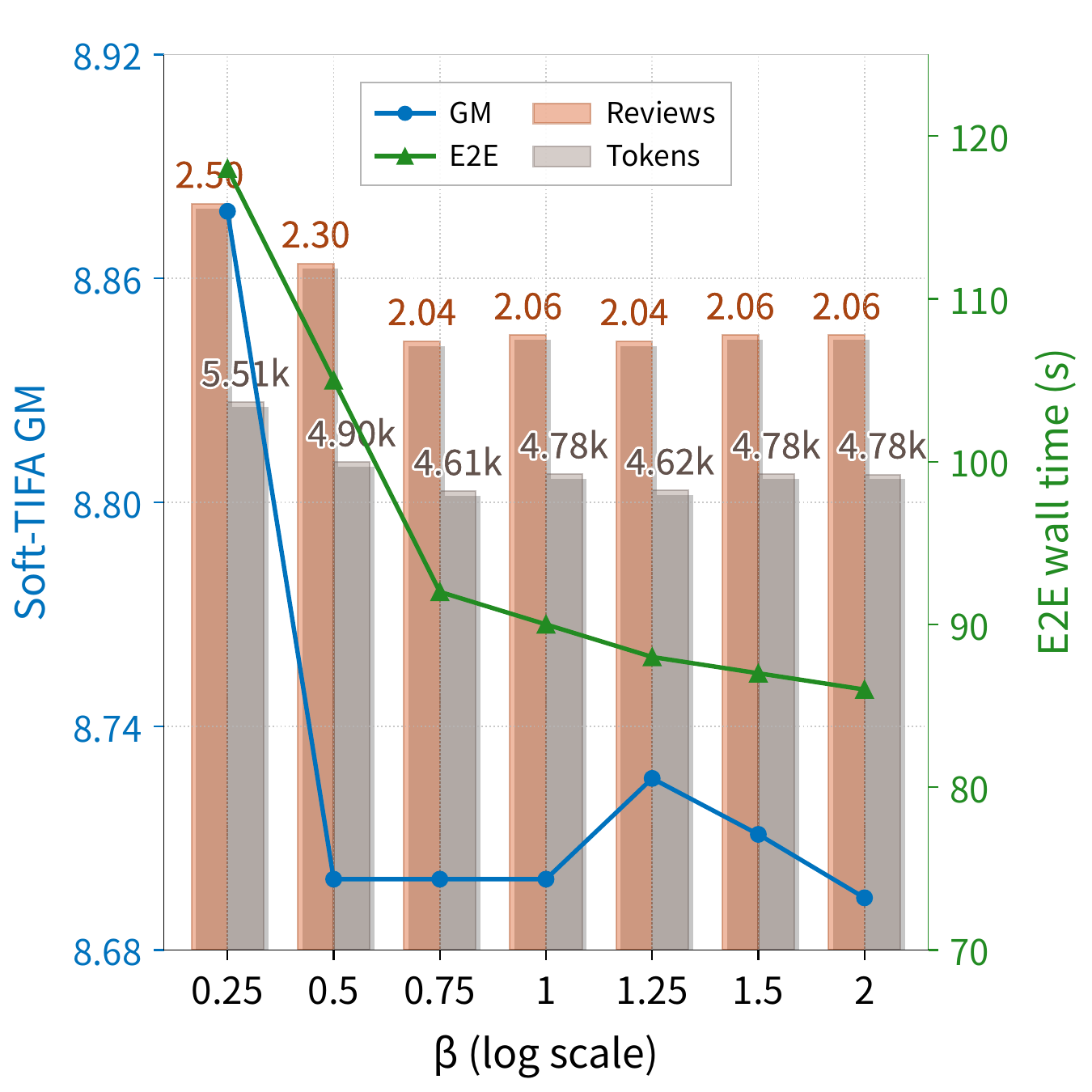}
        \caption{Trigger-threshold sensitivity.}
        \label{fig:exp_trigger}
    \end{subfigure}
    \caption{Quality--cost frontier, closed-loop schedule adaptation, and
    trigger-threshold sensitivity.}
\end{figure*}

Table~\ref{tab:main_quality_efficiency} compares the backbone, three scheduling
baselines, adaptation-required methods, training-free guidance and agent-assisted
generation methods, and internal ablations. Runtime numbers are interpreted
only when the execution setting is comparable; otherwise they provide
quality--cost context. Fig.~\ref{fig:qualitative_comparison} illustrates the
same progression qualitatively, from unconstrained global generation to fixed
regional control and finally adaptive regional scheduling.\\
\textbf{Quality--cost trade-off.}
\textbf{DIFFSCHED} reaches 10.71/53.11 GM/AM with 37.52 NFE and 6.07 GPU-s.
In the AM--NFE plane of Fig.~\ref{fig:exp_pareto}, it provides a favorable
quality--cost operating point. Most importantly, it strictly improves over the
directly comparable scheduling baselines: Region-Size achieves
9.15/51.83 GM/AM with 64.44 NFE and 10.54 GPU-s, while Visual-Complexity
reaches 9.29/52.63 with 85.38 NFE and 13.67 GPU-s.
The Static-Semantic-Schedule reaches 9.76/51.25 GM/AM with 42.95 NFE and
7.55 GPU-s, showing that online rescheduling improves both quality and
computation over a fixed semantic plan.
Thus, \textbf{DIFFSCHED} uses substantially fewer regional evaluations than the
two heuristic schedulers, but this comparison does not by itself establish an
end-to-end speedup over recent spatially adaptive methods. Relative to
reviewing every candidate checkpoint, it improves GM/AM by 0.913/0.705 points
while reducing NFE by 8.0\%, diffusion GPU time by 7.6\%, reviews by 52.4\%,
reviewer tokens by 45.6\%, and measured end-to-end wall time by 40.0\%.
These results indicate that the gain comes from allocating regional
computation more selectively rather than simply using more of it.

Fig.~\ref{fig:exp_pareto} places the scheduling results in the broader
quality--cost context: methods toward the upper left achieve higher
compositional quality with fewer diffusion evaluations, while
\textbf{DIFFSCHED} improves both axes relative to the directly comparable
scheduling baselines. Fig.~\ref{fig:exp_schedule} uses
Fig.~\ref{fig:display} as a representative trajectory and shows how the
executed schedule departs from the initial plan as requirements resolve or
remain difficult. Fig.~\ref{fig:exp_trigger} studies how aggressively
semantic review can be bypassed. Semantic-review and end-to-end costs are
analyzed separately in RQ2 and Appendix~\ref{app:controller_amortization}.

\subsection{RQ2: Component and Scheduling Analysis}
\label{sec:rq2}
\label{sec:ablations}
\label{sec:scheduling_analysis}

\begin{wraptable}{r}{0.45\columnwidth}
\vspace{-1\baselineskip}
\setlength{\abovecaptionskip}{1pt}

\centering
\scriptsize
\renewcommand{\arraystretch}{0.95}

\resizebox{\linewidth}{!}{
\begin{tabular}{lccc}
\toprule
Method
& Reviews $\downarrow$
& Tokens $\downarrow$
& E2E (s) $\downarrow$ \\
\midrule

T2I-Copilot
& 2.96
& 5308.5
& 67.86 \\

ReFocus
& 2.00
& 5321.4
& 59.29 \\

OctoT2I
& 3.48
& 5744.9
& 144.08 \\

\midrule

w/o Planning
& 1.52
& 5219.9
& 45.62 \\

w/o Trigger
& 2.98
& 8810.5
& 60.23 \\

\textbf{DIFFSCHED}
& \textbf{1.40}
& \textbf{4827.9}
& \textbf{42.73} \\

\bottomrule
\end{tabular}
}

\caption{End-to-end overhead comparison.}
\label{tab:semantic_overhead}
\end{wraptable}
RQ2 separates the effects of semantic planning, intermediate review, and the
allocation rule. Internal variants execute their natural schedules rather than
being forced to a matched regional-compute budget; therefore both early
termination and additional computation for unresolved requirements appear in
the measured cost.\\
\textbf{Component ablation.}
The \emph{w/o Planning Agent} variant removes the Stage-I planning role that
constructs the initial requirement-level schedule.  It reduces computation to
23.16 NFE and 3.73 GPU-s, but GM/AM fall to 10.32/49.08 from
10.71/53.11, with the larger loss appearing at the atom level. The \emph{w/o Review Agent} variant retains the initial plan but removes
intermediate semantic diagnosis; it reaches 10.03/51.11 GM/AM with 33.66 NFE
and 5.46 GPU-s. Together, these ablations show that the initial semantic plan
and online visual diagnosis contribute complementary information. The \emph{w/o Trigger} comparison isolates selective review. Reviewing every
candidate checkpoint uses 40.66 NFE and 6.79 GPU-s, versus 37.52 NFE and
6.07 GPU-s for the full method. Table~\ref{tab:semantic_overhead} shows a
larger controller-side difference: the Trigger reduces reviews from 2.98 to
1.40 per image, Reviewer Tokens from 8810.5 to 4827.9, and E2E latency from
60.23 to 42.73 seconds, reductions of approximately 53\%, 45\%, and 29\%,
respectively. GM remains essentially unchanged (10.78 versus 10.71), while
AM increases from 52.47 to 53.11. Selective review therefore reduces both
diffusion and controller cost without sacrificing the atom-level
compositional gain.\\
\textbf{Scheduling comparison.} The heuristic rows in Table~\ref{tab:main_quality_efficiency} provide a
controlled comparison of allocation rules. Region-Size allocates computation
from spatial extent, whereas Visual-Complexity uses appearance-based
difficulty. 
Both spend more diffusion computation than \textbf{DIFFSCHED}
yet attain lower GM and AM. This strict dominance in the quality--NFE plane is
the main scheduling result summarized by Fig.~\ref{fig:exp_pareto}.
Fig.~\ref{fig:exp_schedule} takes Fig.~\ref{fig:display} as an example and explains the mechanism qualitatively:
\textbf{DIFFSCHED} can stop a resolved regional action, continue or strengthen
an unresolved one, and reconsider the allocation at the next checkpoint rather
than committing to a fixed heuristic schedule.

\vspace{-5pt}
\subsection{RQ3: Sensitivity and Robustness of \textbf{DIFFSCHED}}
\label{sec:rq3}
\label{sec:sensitivity_robustness}
\label{sec:exp_trigger}
\label{sec:review_analysis}

\paragraph{Trigger sensitivity.}
We vary the threshold as $\tau_\beta=\beta\tau_0$, with $\beta=1$ the
calibrated default. Fig.~\ref{fig:exp_trigger} shows a clear quality--cost
trade-off. As $\beta$ increases, the bypass region expands: Reviews/Img.
drops from 2.50 at $\beta=0.25$ to 2.06 at $\beta=1$, while Reviewer Tokens
decrease from 5.51k to 4.78k and then saturate. GM shows the opposite trend,
dropping most noticeably between $\beta=0.25$ and $0.5$ and changing only
slightly thereafter. E2E latency decreases overall but is not strictly
monotonic across fresh closed-loop runs. Thus, smaller $\beta$ preserves more
semantic feedback, while larger $\beta$ favors lower controller cost.
For $0<\beta\leq1$, bypasses remain within the conservative calibrated region;
$\beta>1$ is treated only as an empirical operating regime.\\
\textbf{Semantic-agent robustness.}
We next replace the semantic-agent backbone with
MiMo-V2.5~\citep{xiaomi2026mimov25},
Qwen3-VL-8B/2B~\citep{bai2025qwen3vl}, and
DeepSeek-VL-7B~\citep{lu2024deepseekvl}, while keeping the semantic schema,
candidate checkpoints, review format, admissible actions, diffusion backbone,
and generation settings fixed.
Table~\ref{tab:sensitivity_robustness} shows a clear controller
quality--cost trade-off.
MiMo-V2.5 achieves the strongest GM/AM (10.71/53.11), but also incurs the
largest review workload and end-to-end latency among the tested backbones.
Smaller models progressively reduce review frequency, token use, and latency;
Qwen3-VL-2B reduces E2E latency from 42.73\,s to 25.84\,s, with a moderate
decrease in AM from 53.11 to 51.86.
The scheduling interface therefore remains effective across semantic-agent
capacities, while the controller backbone determines a practical
quality--latency operating point.
Additional fixed-frequency review experiments, Trigger calibration,
checkpoint placement, per-agent runtime, and qualitative failure cases are
reported in the appendix.

\begin{table*}[t]
\setlength{\abovecaptionskip}{0.1cm}
\setlength{\belowcaptionskip}{-0.3cm}
\centering
\scriptsize
\resizebox{\textwidth}{!}{
\begin{tabular}{lccccccc}
\toprule
Configuration
& GM $\uparrow$
& AM $\uparrow$
& NFE $\downarrow$
& Diff. GPU-s $\downarrow$
& Reviews / Img. $\downarrow$
& Rev. Tokens $\downarrow$
& E2E Wall $\downarrow$ \\
\midrule

MiMo-V2.5~\citep{xiaomi2026mimov25}
& \textbf{10.71}
& \textbf{53.11}
& 37.52
& 6.07
& 1.40
& 4827.90
& 42.73 \\

Qwen3-VL-8B~\citep{bai2025qwen3vl}
& 10.67
& 52.74
& 36.30
& 5.48
& 1.32
& 4210.40
& 38.56 \\

DeepSeek-VL-7B~\citep{lu2024deepseekvl}
& 10.64
& 52.31
& 35.68
& 5.21
& 1.25
& 3824.60
& 33.72 \\

Qwen3-VL-2B~\citep{bai2025qwen3vl}
& 10.62
& 51.86
& \textbf{35.06}
& \textbf{5.15}
& \textbf{1.08}
& \textbf{3012.80}
& \textbf{25.84} \\

\bottomrule
\end{tabular}}
\caption{
Semantic-agent backbone robustness with the remaining framework fixed.
E2E Wall reports measured prompt-to-image latency under each configuration.
}
\label{tab:sensitivity_robustness}
\end{table*}

\vspace{-5pt}
\section{Conclusion}
\label{sec:conclusion}

We presented \textbf{DIFFSCHED}, a closed-loop semantic computation scheduler
for compositional text-to-image generation. It combines semantic planning,
a lightweight diffusion-side Trigger, and selective semantic review to adapt
regional computation during sampling rather than following a fixed schedule.
Experiments on GenEval~2 and T2I-CompBench++ show improved
quality--computation trade-offs over heuristic and static semantic scheduling,
while reducing unnecessary regional denoising and review overhead. Our
analysis characterizes when a low residual can support both stopping regional
continuation and bypassing semantic review under conservative calibration.
These results indicate that effective compositional generation depends not
only on what control is applied, but also on when and where computation is
allocated. Future work will focus on stronger calibration, cheaper semantic
feedback, and transfer across diffusion backbones and generation settings.

\bibliography{ref_validated}
\bibliographystyle{iclr2027_conference}

\newpage
\appendix
\section*{Appendix}
\appendix

The appendix provides supplementary materials that support the main paper.
The contents are organized as follows:

\begin{itemize}[leftmargin=*]
    \item \textbf{Appendix~\ref{sec:related_work}: Expanded Related Work.}
    Provides a more comprehensive discussion of related studies and positions our work within the broader literature.

    \item \textbf{Appendix~\ref{app:trigger_theory}: Detailed Theoretical Analysis.}
    Presents additional theoretical formulations, derivations, proofs, and supporting analysis omitted from the main text for brevity.

    \item \textbf{Appendix~\ref{app:controller_amortization}: Cost Analysis.}
    Provides a detailed analysis of the computational and operational costs of the proposed approach, together with relevant comparisons and implementation considerations.

    \item \textbf{Appendix~\ref{sec:appendix_experiments}: Additional Experiments.}
    Reports supplementary experimental settings, implementation details, additional results, and analyses that complement the experiments presented in the main paper.
    \item \textbf{Appendix~\ref{sec:algorithm}: Pseudocode.} Summarizes the complete inference procedure.
\end{itemize}


\section{Related Work}
\label{sec:related_work}

\newcolumntype{L}[1]{>{\raggedright\arraybackslash}p{#1}}
\begin{table*}[htp]
\centering
\scriptsize
\setlength{\tabcolsep}{5pt}
\renewcommand{\arraystretch}{1.12}

\begin{tabular}{
@{}
L{0.20\textwidth}
L{0.22\textwidth}
L{0.22\textwidth}
L{0.28\textwidth}
@{}
}
\toprule

\textbf{Method family}
&
\textbf{What is adapted}
&
\textbf{Decision signal}
&
\textbf{Relation to \textbf{DIFFSCHED}}
\\

\midrule

\textbf{Regional / compositional control}
\par\vspace{2pt}
{\footnotesize
BoxDiff~\citep{xie2023boxdiff}
\par
MultiDiffusion~\citep{bartal2023multidiffusion}
\par
MCCD~\citep{li2025mccd}
}
&
Spatial constraints,
regional conditions,
or regional diffusion branches
&
Prompt decomposition,
layouts, masks,
and scene structure
&
Provides regional-control primitives
and structured semantic targets that
\textbf{DIFFSCHED} schedules over time.
\\

\addlinespace[5pt]

\textbf{Conditioning adaptation}
\par\vspace{2pt}
{\footnotesize
Detail++~\citep{chen2025detailpp}
\par
TexTailor~\citep{li2026textailor}
}
&
Prompt detail
or stage-specific
textual conditioning
&
Conditioning structure
and denoising stage
&
Adapts conditioning rather than jointly
scheduling regional execution
and semantic review.
\\

\addlinespace[5pt]

\textbf{Semantic / agentic feedback}
\par\vspace{2pt}
{\footnotesize
SLD~\citep{wu2024sld}
\par
T2I-Copilot~\citep{chen2025t2icopilot}
\par
coDrawAgents~\citep{li2026codrawagents}
\par
M3~\citep{yang2026m3}
}
&
Layout correction,
editing, regeneration,
or iterative refinement
&
Language-model reasoning
and visual feedback
&
Supports adaptive semantic reasoning,
but generally acts at generation,
editing, or refinement granularity
rather than scheduling regional
denoising intervals.
\\

\addlinespace[5pt]

\textbf{Within-trajectory feedback}
\par\vspace{2pt}
{\footnotesize
Inference Intervention~\citep{guo2025intervention}
\par
PromptLoop~\citep{lee2026promptloop}
}
&
Latent restoration,
corrective control,
or prompt updates
&
Intermediate generation states
and semantic feedback
&
Closest in feedback timing.
\textbf{DIFFSCHED} additionally decides
whether semantic feedback is worth
acquiring and how much regional
computation follows.
\\

\addlinespace[5pt]

\textbf{Adaptive diffusion computation}
\par\vspace{2pt}
{\footnotesize
RAS~\citep{liu2026ras}
\par
RALU~\citep{jeong2026ralu}
\par
SDiT~\citep{lin2026sdit}
\par
HSA~\citep{chu2026hsa}
}
&
Region, resolution,
token, or denoising-step
allocation
&
Model dynamics,
spatial complexity,
or artifact indicators
&
Motivates non-uniform computation,
but does not directly diagnose
explicit prompt requirements.
HSA operates on video generation.
\\

\addlinespace[5pt]

\textbf{Distributed diffusion execution}
\par\vspace{2pt}
{\footnotesize
DistriFusion~\citep{li2024distrifusion}
\par
PipeFusion~\citep{fang2025pipefusion}
\par
STADI~\citep{liang2025stadi}
\par
SwiftFusion~\citep{yang2026swiftfusion}
}
&
Patch, layer, step,
or sequence placement
across devices
&
Hardware capacity,
topology, workload,
and communication
&
Complementary systems layer.
Requirement-level schedules could
inform future device allocation,
but multi-device execution
is not evaluated here.
\\

\midrule

\textbf{DIFFSCHED}
&
\textbf{Requirement-level regional actions,
duration, strength, and review}
&
\textbf{Regional--global residuals
and selective semantic diagnosis}
&
\textbf{Jointly revises regional computation
and semantic-information acquisition
over short execution intervals.}
\\

\bottomrule
\end{tabular}

\caption{
Taxonomy of related inference-time mechanisms.
Methods are ordered from semantic generation control to computation
and systems scheduling. Categories denote their primary mechanism
and are not mutually exclusive.
}
\label{tab:rw_mechanisms}
\end{table*}

This appendix expands the discussion in Sec.~\ref{sec:background}. We first
review compositional control, adaptive diffusion inference, and feedback-guided
agents, then discuss model adaptation, distributed execution, the theoretical
basis of selective review, and evaluation. These distinctions matter because
methods can improve composition through different mechanisms: changing the
generator, improving its conditions, revising a generated image, or changing
which inference operations are executed. Our comparison focuses on the unit of
control, the feedback used to update it, and the computation required to obtain
that feedback, rather than treating all inference-time interventions as the
same form of scheduling.

\subsection{Compositional Text-to-Image Generation and Regional Control}
\label{sec:rw_compositional_control}

\paragraph{Attention-based control.}
Early training-free approaches improve prompt adherence by modifying how text
conditions influence denoising. Structured Diffusion Guidance uses linguistic
structure to separate the conditioning associated with individual concepts and
reduce incorrect composition~\citep{feng2023structured}. Attend-and-Excite
intervenes in cross-attention to strengthen neglected subjects and address
subject omission~\citep{chefer2023attend}. These methods show that a pretrained
generator can fail even when the prompt contains the necessary information:
the problem can lie in how that information is used during sampling.
Attention Refocusing further constrains self- and cross-attention with layouts
to improve object placement and spatial organization~\citep{phung2024refocus}.
ISAC distinguishes early instance formation from subsequent semantic binding:
it first stabilizes class-agnostic layouts using self-attention and then binds
cross-attention semantics to those instances~\citep{jo2025isac}. This distinction
is relevant to scheduling because different controls need not be equally useful
at every denoising phase. However, attention strength or separation is not itself
a verification that a requested relation or count has been satisfied.

\paragraph{Spatial grounding and regional generation.}
GLIGEN adds trainable grounding components to a frozen diffusion backbone,
allowing generation to respond to grounded concepts and spatial
inputs~\citep{li2023gligen}. BoxDiff instead imposes box-based constraints during
sampling without additional parameter training~\citep{xie2023boxdiff}. The two
methods therefore offer spatial control through different deployment paths:
freezing the original generator does not imply that every added component is
training-free. MultiDiffusion coordinates multiple diffusion predictions through
shared spatial constraints and supports region-specific conditions without
retraining~\citep{bartal2023multidiffusion}. Such fusion methods provide a useful
execution primitive for composition, but evaluating several conditions can add
work beyond the global denoising path. The relevant cost depends on the active
conditions, their spatial resolution, and their duration, not only on the number
of global sampling steps. Moreover, a relation can require joint control of
multiple entities; independent object boxes need not encode the intended
interaction.

\paragraph{Language-guided scene decomposition.}
LLM-grounded Diffusion translates text into captioned layouts before generating
images with a pretrained diffusion model~\citep{lian2024llmgrounded}. RPG combines
recaptioning, regional planning, and complementary regional diffusion, and also
supports iterative generation and editing~\citep{yang2024rpg}. MCCD assigns
scene-understanding tasks to specialized agents, then uses their descriptions
and spatial information in hierarchical compositional diffusion with regional
enhancement~\citep{li2025mccd}. These methods establish that language and
multimodal models can supply actionable structure rather than merely rewrite a
prompt. They also provide important antecedents for the structured requirement
set and semantic groups used by \textbf{DIFFSCHED}. Our distinction is not the
use of agents or decomposition itself, but the subsequent allocation of
regional execution and the decision to acquire further semantic observations.
It would be inaccurate to describe all language-guided methods as static, since
RPG already incorporates a feedback loop.

\paragraph{Conditioning schedules and detail refinement.}
Some recent methods modify when or where conditioning enters the generator.
Detail++ uses Progressive Detail Injection to introduce simplified-to-detailed
prompts across denoising stages, together with attention-based alignment to
preserve layout~\citep{chen2025detailpp}. TexTailor examines the contribution of
text guidance across transformer blocks and tailors that guidance at inference
time~\citep{li2026textailor}. These are related forms of selective intervention,
even though their controlled units differ from semantic-group denoiser branches.
Accordingly, the meaningful distinction is not ``scheduled'' versus
``unscheduled'' generation in an unrestricted sense. It is whether the method
jointly revises requirement-level regional work and the semantic inspection
used to decide that work. Conditioning schedules and regional refinement can
also supply actions for such a scheduler when their implementation is
compatible with the backbone.

\subsection{Efficient and Spatially Adaptive Diffusion Inference}
\label{sec:rw_adaptive_inference}

\paragraph{Solvers, learned acceleration, and feature reuse.}
DPM-Solver reduces the evaluations required to integrate the diffusion ODE
through a specialized high-order solver, without additional
training~\citep{lu2022dpmsolver}. Consistency Models take a different route,
learning a mapping that supports one- or few-step generation; they can be
trained directly or distilled from a diffusion model~\citep{song2023consistency}.
DeepCache exploits temporal redundancy by reusing high-level U-Net features
while updating other features during denoising~\citep{ma2024deepcache}. These
approaches respectively change numerical integration, the learned generative
mapping, or the amount of recomputed model work. They need not change the
semantic decomposition of a prompt. In principle, some could be combined with
regional scheduling, but compatibility is not automatic: altered solver steps,
features, or prediction statistics can change the meaning and calibration of a
residual-based trigger.

\paragraph{Spatially selective execution.}
RAS uses the spatial and temporal persistence of model focus to update selected
regions while reusing predictions elsewhere~\citep{liu2026ras}. RALU addresses
mixed-resolution generation, including aliasing and noise--timestep mismatch,
and selectively upsamples regions that need higher-resolution
processing~\citep{jeong2026ralu}. JiT uses sparse anchor-token computation and
deterministic micro-flow updates to support training-free spatial acceleration
of diffusion transformers~\citep{sun2026jit}. These methods differ in how they
preserve information outside actively computed regions. Skipping a full model
evaluation is not necessarily equivalent to freezing that region's latent
state. Their shared implication for our problem is that useful inference work
is spatially uneven, while global consistency still requires information to
flow between regions.

SDiT is particularly close in its explicit regional scheduling. It combines
semantic-aware clustering, complexity-driven regional updates, and
boundary-aware refinement without model retraining~\citep{lin2026sdit}.
Therefore, neither regional adaptation nor the use of semantic structure alone
is a sufficient novelty claim for \textbf{DIFFSCHED}. The distinction lies in
the scheduling target and observation policy: SDiT allocates backbone work from
regional complexity, whereas our framework attaches additional interventions
to explicit prompt requirements and decides when a Review Agent should inspect
those requirements. A visually simple region can still contain an unresolved
count or relation, and a visually complex region need not require another
semantic review. These are motivations for requirement-level control, not a
claim that complexity-based methods are universally inferior.

\paragraph{Token-dependent denoising duration.}
Heterogeneous Step Allocation assigns different denoising durations to
spatiotemporal tokens using velocity dynamics~\citep{chu2026hsa}. Its
key--value cache preserves access to full-sequence context, while a cached Euler
update advances skipped-token latents without additional model evaluations.
HSA is a video-generation method, but it provides a relevant example of varying
computation across both space and time. Its allocation signal concerns token
dynamics rather than an explicit diagnosis of unsatisfied image-prompt
requirements. Together with regional acceleration, it supports the motivation
that not every pixel or token needs the same refinement effort. This does not
mean that backgrounds may violate the prompt: the desired outcome remains a
coherent, faithful image, with computation concentrated where further work is
useful.

\paragraph{Inference-time search.}
Additional test-time computation can also be spent on searching for better
samples rather than extending a single denoising path. Ma et al. study
inference-time scaling through noise search and verifier-guided candidate
selection~\citep{ma2025inferencescaling}. This changes the comparison from
``how many steps?'' to ``which inference operation is worth its cost?''
Candidate search, model routing, regional control, and semantic review consume
different resources. A scheduler that reduces regional evaluations therefore
should not be credited with reducing total inference cost unless search,
verification, and other policy-dependent work are included in the accounting.

\subsection{Multi-Agent Reasoning and Feedback-Guided Adaptive Generation}
\label{sec:rw_agentic_feedback}

\paragraph{Planning, checking, and editing.}
SLD uses language-model feedback to detect and correct compositional errors
in generated images, forming a self-correction loop without additional
training~\citep{wu2024sld}. T2I-Copilot separates prompt interpretation,
generation, and output evaluation, allowing quality feedback to guide iterative
regeneration~\citep{chen2025t2icopilot}. These systems show why semantic reasoning
is useful beyond initial prompt parsing. They also illustrate a different
feedback granularity from an intermediate diffusion checkpoint: evaluating and
repairing an output can involve another generation or editing operation rather
than a short continuation of the existing regional schedule.

More recent agent frameworks make the representation of requirements and their
dependencies increasingly explicit. coDrawAgents combines task routing,
priority-based object grouping, planning against an evolving canvas, and layout
checking before painting~\citep{li2026codrawagents}. M3 organizes multimodal
reasoning into planning, checking, refinement, editing, and verification across
multiple rounds~\citep{yang2026m3}. These approaches already incorporate
prioritization and adaptation; they should not be described merely as
one-time scene parsers. Their relation to \textbf{DIFFSCHED} is instead that
structured diagnosis can inform a sequence of actions, while our scheduler
operates on regional computation intervals and explicitly gates acquisition of
that diagnosis. Agent-assessed improvement should also be distinguished from a
guarantee of improvement under an independent evaluation metric.

Iterative refinement has been studied directly as an alternative to allocating
all additional computation to parallel samples. Jaiswal et al. use a multimodal
critic to guide sequential correction of compositional images and compare that
process with parallel generation and selection~\citep{jaiswal2026iterative}.
R3-Bench distinguishes identifying an error from proposing an effective repair,
and R3-Refiner uses reinforcement learning to improve reflective
correction~\citep{wang2026r3}. These results motivate separating the Review
Agent from the Scheduler: an accurate failure description is useful only if it
leads to an appropriate, affordable action. They do not imply that any particular
review frequency or scheduling policy is optimal.

\paragraph{Feedback within an ongoing trajectory.}
Inference Intervention detects structural problems during denoising and can
resume from an earlier latent with revised layout
information~\citep{guo2025intervention}. Dynamic VLM-Guided Negative Prompting
uses intermediate image predictions to update negative conditions at selected
sampling stages~\citep{chang2025dynamicvlm}. PromptLoop trains a multimodal
prompt-refinement policy with reinforcement learning so that prompts can be
updated from latent feedback during sampling, while leaving the image
generator's weights unchanged~\citep{lee2026promptloop}. These methods are
closer to our feedback setting than output-only regeneration because their
observations affect an unfinished sample. They differ in the action being
revised: layout and rollback, negative conditioning, or prompt text, rather
than a common requirement-level allocation of regional actions and durations.

\paragraph{Observation cost and execution cost.}
Feedback-guided methods raise two distinct decisions: whether the current
action should continue, and whether another semantic observation would change
the next action. The residual trigger in \textbf{DIFFSCHED} addresses the first
using predictions already available from active branches, and reserves
semantic inspection for states where the cheap signal is insufficient or a
mandatory check is due. This is narrower than treating the residual as a
semantic score. It also differs from assuming every review is valuable: its
usefulness depends on observability, diagnosis quality, available corrective
actions, and remaining sampling time. Review overhead is deployment-dependent;
it should be measured rather than presumed to dominate every system.

\subsection{Learning, Self-Evolution, and Deployment Requirements}
\label{sec:rw_deployment}

\paragraph{What requires adaptation?}
Diffusion-DPO adapts a generator to preference data using a diffusion-specific
preference objective~\citep{wallace2024diffusiondpo}. BiDPO extends
preference-based compositional alignment through bimodal preferences and
region-aware optimization~\citep{liu2026bidpo}. These methods modify the
trained generator, whereas GLIGEN trains added grounding components and
PromptLoop trains a feedback policy while retaining a frozen image
backbone~\citep{li2023gligen,lee2026promptloop}. Thus, ``frozen backbone,''
``training-free controller,'' and ``plug-and-play deployment'' describe
different properties. An inference-time interface can be convenient even when
its checkpoint or controller was produced by substantial method-specific
training.

OctoT2I introduces another preparation mechanism: a self-evolving
Propose--Solve--Evaluate--Learn process builds a capability knowledge base for
stateful, multi-round tool routing~\citep{jiang2026octot2i}. This is not
synonymous with parameter fine-tuning, but it is additional preparation that
can affect deployment comparisons. RouteT2I instead considers routing an entire
text-to-image request between a lightweight edge generator and a larger cloud
model using predicted quality and cost~\citep{xin2025routet2i}. Both are relevant
to allocation, but their decision unit is a model or tool invocation rather
than an additional regional prediction within one diffusion trajectory.

\paragraph{Comparison with plug-and-play scheduling.}
For this paper, it is useful to distinguish methods requiring task-specific
training or offline preparation, inference-time generation/control methods,
and policies that explicitly allocate regional diffusion work. These are
operational comparison categories, not mutually exclusive claims about all
capabilities of each system. A prepared knowledge base can be distributed as a
plug-and-play artifact, and a training-free method can still require prompt
design, profiling, or calibration. \textbf{DIFFSCHED} itself uses residual
calibration; it should not be described as requiring no preparation whatsoever.
The most direct scheduling comparison therefore holds the generator, semantic
representation, regional primitives, and evaluation protocol fixed, then varies
the allocation and review policy. Comparisons with broader generation systems
remain informative, but do not isolate that mechanism on their own.

\subsection{Distributed Inference and Prospective Multi-Device Collaboration}
\label{sec:rw_distributed}

\paragraph{Execution across devices.}
DistriFusion distributes high-resolution diffusion computation over image
patches and reuses context from previous steps to overlap communication with
computation~\citep{li2024distrifusion}. PipeFusion partitions patches and model
layers to construct a pipeline for diffusion-transformer inference, exploiting
inter-step similarity to reduce pipeline overhead~\citep{fang2025pipefusion}.
STADI jointly allocates step and patch workloads to accommodate heterogeneous
GPU capabilities~\citep{liang2025stadi}. SwiftFusion addresses distributed
sequence parallelism through topology-aware partitioning and communication
optimizations, including Torus Attention and one-sided
communication~\citep{yang2026swiftfusion}. These works expose hardware and
communication constraints that are absent from a simple count of denoiser
evaluations. Their objective is to execute a workload efficiently, not
necessarily to decide whether a particular semantic requirement warrants
additional intervention.

\paragraph{Semantic allocation and device placement.}
Requirement-level scheduling could complement these execution systems by
exposing which regional actions are active, which can terminate, and when a
semantic review is needed. A future runtime could use that information when
placing work across devices or deciding whether communication is justified by
the expected remaining computation. This is a prospective extension of
\textbf{DIFFSCHED}, not a multi-device capability evaluated in this paper.
There are important dependencies: regional branches share the current latent,
fusion can couple overlapping supports, and a review can change subsequent
work. Treating each region as an independent job would therefore be
incorrect. Hardware heterogeneity, batching opportunities, context exchange,
and synchronization must be considered together with semantic priority.

The distinction also clarifies why regional NFE savings cannot establish a
multi-device speedup. Shortening one branch may help only if it removes work
from the critical path or releases resources that other branches can use.
Conversely, dispatching a small intervention to another device can cost more in
communication than it saves in computation. Distributed diffusion research
therefore motivates explicit schedules, but the benefit of coupling those
schedules to device placement requires a separate systems evaluation.

\subsection{Event-Triggered Computation, Information Value, and Calibration}
\label{sec:rw_event_information}

\paragraph{Event-triggered control.}
Tabuada studies event-triggered execution of stabilizing control tasks as an
alternative to uniformly periodic updates~\citep{tabuada2007event}. The useful
connection is the separation between inexpensive monitoring and a more costly
control update. However, a stability guarantee for a specified dynamical
system does not transfer directly to semantic image correctness. In
\textbf{DIFFSCHED}, the monitored residual measures regional/global prediction
disagreement, and semantic utility must be related to that signal through
additional assumptions and calibration. The control analogy motivates the
architecture; it is not a substitute for validating those assumptions.

\paragraph{Value of semantic observations.}
Howard's information-value formulation evaluates an observation by the
improvement it enables in subsequent decisions~\citep{howard1966information}.
This differs from measuring uncertainty or information content alone: a
Reviewer can be uncertain about a detail even when no available action would
profitably correct it. Conversely, a small but actionable observation can be
valuable. The distinction motivates our separate treatment of continuation
utility and review value. The theoretical statements concern modeled
checkpoint-level decisions; they do not assert that an approximate
Reviewer--Scheduler implements an optimal policy or that every high residual
indicates a semantic failure. Joint stopping and trajectory-level statements
need the additional action-value and continuation conditions specified in the
proof appendix.

\paragraph{Calibration and adaptive trajectories.}
Conformal prediction provides a related framework for finite-sample marginal
uncertainty guarantees under appropriate exchangeability
conditions~\citep{angelopoulos2021conformal}. Distribution-free conditional
coverage, however, is substantially more restrictive and cannot generally be
obtained in its strongest form without further
assumptions~\citep{barber2019limits}. These distinctions matter when fitting
upper envelopes for a residual-based decision: coverage over a held-out
population is not a pointwise guarantee at every future adaptive checkpoint.
We discuss these tools as relevant uncertainty methodology, not as a claim
that \textbf{DIFFSCHED} implements a conformal guarantee. Likewise, raising a
threshold skips at least as many reviews on a common replayed score sequence,
but new closed-loop runs can visit different states. An observed online
review-count trend must remain an empirical result unless stronger coupling
conditions are established.

\subsection{Compositional Evaluation and Efficiency Accounting}
\label{sec:rw_evaluation}

\paragraph{Requirement-level evaluation.}
TIFA converts prompt content into visual questions and evaluates faithfulness
through question answering, providing more localized diagnostics than a single
image--text similarity score~\citep{hu2023tifa}. GenEval evaluates object-centric
properties such as co-occurrence, position, count, and color with detection-based
checks~\citep{ghosh2023geneval}. T2I-CompBench++ broadens compositional testing
across attribute binding, object relationships, numeracy, and complex
compositions~\citep{huang2025t2icompbenchpp}. GenEval~2 expands primitive
coverage and compositional difficulty while examining benchmark drift and
introducing Soft-TIFA-based evaluation~\citep{kamath2025geneval2}. These
benchmarks support requirement-level analysis, but their evaluators have their
own error modes; no single score establishes that every part of a prompt is
correct.

For a feedback-driven generator, the runtime Reviewer and the final evaluator
also have different roles. The Reviewer supplies a diagnosis that can change
execution, whereas evaluation measures the resulting image against the original
request. Reporting only the controller's own confidence would conflate those
roles. Independent evaluation, category-level breakdowns, and prompt-matched
visual examples help distinguish successful generation from a controller merely
accepting its own output. Case studies should include the original prompt,
relevant requirements, and the actual schedule or review decisions when those
decisions are used to explain an outcome. Attractive images without recorded
execution do not establish why the scheduler helped.

\paragraph{Which cost is reduced?}
A quality--cost comparison should identify the measured resource. Denoiser
evaluations describe algorithmic diffusion work; elapsed diffusion GPU time
also reflects batch shape, resolution, caching, and implementation. End-to-end
latency includes semantic planning, preview decoding, review, rescheduling,
communication, and all repeated computation on the generation path. The
acceleration mechanisms above change different parts of that path, so equal
NFE does not imply equal runtime~\citep{ma2024deepcache,li2024distrifusion}.
Similarly, token counts describe semantic-model workload but are not a
hardware-independent measure of latency. For direct scheduling comparisons,
we use each policy's actual execution cost rather than forcing all policies
to consume a hard regional budget. Offline training, knowledge acquisition,
and calibration are separate preparation costs and should not be confused
with prompt-to-image latency or silently attributed to the same measurement.

\subsection{Positioning of DIFFSCHED}
\label{sec:rw_positioning}

Table~\ref{tab:rw_mechanisms} summarizes the distinction between changing
conditioning, allocating backbone computation, obtaining semantic feedback,
and placing computation on devices. Several methods combine more than one
mechanism; the table identifies their principal intervention rather than
assigning exclusive capabilities. In particular, existing work already
includes closed-loop editing, semantic grouping, regional scheduling, and
adaptive token execution. Our contribution is not any one of these concepts in
isolation. \textbf{DIFFSCHED} couples explicit requirement-level regional
actions with a two-level observation policy: inexpensive prediction residuals
screen continuation decisions, and semantic review is acquired when a more
informative diagnosis is needed or a mandatory check applies.


This positioning also defines the scope of the evidence. Comparisons with a
static semantic schedule test online revision while retaining the initial
semantic representation; comparisons with regional heuristics test the choice
of allocation signal; and trigger ablations test selective observation. Broader
baselines establish context across generation strategies, not universal
superiority over every adaptation or execution mechanism. The residual remains
an execution signal rather than a semantic correctness score, and the
multi-device extension remains prospective. Keeping these distinctions explicit
allows the empirical and theoretical results to support the joint scheduling
claim without implying that all forms of adaptive generation are new.

\section{Proofs for the Dual-Certificate Trigger}
\label{app:trigger_theory}

This appendix gives the statements and proofs supporting
Sec.~\ref{sec:theory}. We retain the distinction between regional stopping,
the value of semantic information, and the stronger conditions required for
joint policy improvement. A calibrated residual supplies a certificate only
at states where the assumed upper bounds hold. Neither the algebra below nor
fitting an envelope to a finite sample establishes those bounds everywhere.

\subsection{Notation and Checkpoint-Level Objective}

Let $c_q$ be a checkpoint and $\mathcal I_q=[c_q,c_{q+1})$ the following
interval. The active semantic groups are indexed by $\mathcal A_q$.
For $u_m\in\mathcal A_q$, let $k\in\{0,\ldots,H_q\}$, with
$H_q=|\mathcal I_q|\geq1$, be the number of additional regional evaluations.
This integer range is an analytical relaxation of the implementation's
allocation grid $\mathcal K_q=\mathcal K\cap\{0,\ldots,H_q\}$, with
$0\in\mathcal K_q$. Any coordinate-wise comparison fixes the positions of
those evaluations, the other actions, and the continuation rule; changing
these choices changes the utility function being compared.

Let $x_q$ represent information available to the decision rule without a new
semantic review, including the execution summaries needed for the decision.
The semantic observation $Y_q$ is additional information supplied by the
Reviewer. Conditional utilities below use a common model of outcomes before
and after observing $Y_q$. They are not values assigned to a review merely
because the Reviewer reports high confidence.

The coefficients $\lambda_{\mathrm D}>0$ and $\lambda_{\mathrm R}>0$ price,
respectively, one additional regional evaluation and the current semantic
observation in the same units as utility. They are analytical cost weights,
not raw seconds or token counts. For group $u_m$, let $U_{m,q}(k)$ be its
expected utility, including the chosen continuation value. The local
objective is
\begin{equation}
    J_{m,q}^{\mathrm D}(k)
    =U_{m,q}(k)-\lambda_{\mathrm D}k.
    \tag{A1}
    \label{eq:app_local_objective}
\end{equation}

\paragraph{Assumption A1 (Diminishing regional utility).}
For each modeled active group,
\begin{equation}
    \Delta U_{m,q}(k+1)\leq\Delta U_{m,q}(k),
    \qquad
    \Delta U_{m,q}(k)=U_{m,q}(k)-U_{m,q}(k-1),
    \tag{A2}
    \label{eq:app_diminishing}
\end{equation}
for $1\leq k<H_q$. Marginal utilities are defined for $1\leq k\leq H_q$
and may be negative. This assumption concerns each specified one-dimensional
continuation problem; it does not assume that overlapping regional controls
are independent or that their utilities add.

\subsection{Regional Stopping}

\paragraph{Proposition A1 (Marginal-gain stopping rule).}
Under Assumption~A1,
\begin{equation}
    K_{m,q}^{*}
    =\max\!\left(
        \{1\leq k\leq H_q:
        \Delta U_{m,q}(k)\geq\lambda_{\mathrm D}\}\cup\{0\}
    \right)
    \tag{A3}
    \label{eq:app_stopping_rule}
\end{equation}
is the largest optimizer of Eq.~\ref{eq:app_local_objective} on
$\{0,\ldots,H_q\}$. If $\Delta U_{m,q}(1)<\lambda_{\mathrm D}$, zero is
uniquely optimal. If $\Delta U_{m,q}(1)=\lambda_{\mathrm D}$, zero is still
optimal, but a positive allocation can tie and the largest optimizer need
not be zero.

\paragraph{Proof.}
For $1\leq k\leq H_q$,
\begin{align}
    J_{m,q}^{\mathrm D}(k)-J_{m,q}^{\mathrm D}(k-1)
    &=U_{m,q}(k)-U_{m,q}(k-1)-\lambda_{\mathrm D}\notag\\
    &=\Delta U_{m,q}(k)-\lambda_{\mathrm D}.
    \tag{A4}
\end{align}
These increments are non-increasing. If no increment is nonnegative, every
positive allocation has lower objective than zero. Otherwise, let $k^*$ be
the last index with a nonnegative increment. The objective is non-decreasing
up to $k^*$ and strictly decreasing afterward, so $k^*$ is its largest
optimizer. If the first increment is strictly negative, so are all subsequent
increments, making zero the unique optimizer. If the first is zero, a
zero-increment plateau can tie with zero; no later increment can be positive.
This proves each assertion.
\hfill$\square$

\paragraph{Corollary A1.}
If $\Delta U_{m,q}(1)\leq\lambda_{\mathrm D}$, then
$0\in\operatorname*{arg\,max}_{0\leq k\leq H_q}J_{m,q}^{\mathrm D}(k)$.
The same holds on any feasible allocation subset containing zero, including
$\mathcal K_q$. Equation~\ref{eq:app_stopping_rule} need not itself select a
point in $\mathcal K_q$; a positive implemented allocation must instead
maximize the objective over that grid.

\subsection{Semantic Review as Value of Information}

Review supplies an observation rather than directly changing the latent,
which gives a value-of-information comparison~\citep{howard1966information}.
Condition on pre-review information $x_q$, and let $\mathfrak A_q$ be a
finite, nonempty action set available both with and without review. An action
can encode an entire next-interval schedule. For $a\in\mathfrak A_q$,
$Q_q(a;x_q,Y_q)$ is the conditional expected downstream utility, net of the
cost of the generation action and its continuation but excluding the current
review cost. Assume these values are integrable. The no-review value is
\begin{equation}
    V_q^{\mathrm N}(x_q)
    =\max_{a\in\mathfrak A_q}
    \mathbb E_{Y_q\mid x_q}[Q_q(a;x_q,Y_q)].
    \tag{A5}
    \label{eq:app_no_review_value}
\end{equation}
After review, the action may depend on $Y_q$, giving
\begin{equation}
    V_q^{\mathrm R,gross}(x_q)
    =\mathbb E_{Y_q\mid x_q}
    \left[\max_{a\in\mathfrak A_q}Q_q(a;x_q,Y_q)\right].
    \tag{A6}
    \label{eq:app_gross_review_value}
\end{equation}
The gross value of the observation is
\begin{equation}
    \mathcal I_q(x_q)
    =V_q^{\mathrm R,gross}(x_q)-V_q^{\mathrm N}(x_q).
    \tag{A7}
    \label{eq:app_voi}
\end{equation}
The same action set is essential: any action available without review remains
available after review, so the information can be ignored. An implementation
that imposes different action sets must include those restrictions explicitly
in the comparison.

\paragraph{Proposition A2 (Non-negativity and review criterion).}
For every such $x_q$, $\mathcal I_q(x_q)\geq0$. With review cost
$\lambda_{\mathrm R}$,
\begin{equation}
    V_q^{\mathrm R}(x_q)
    =V_q^{\mathrm R,gross}(x_q)-\lambda_{\mathrm R},
    \tag{A8}
    \label{eq:app_net_review_value}
\end{equation}
and optimal review-conditioned selection is strictly preferable to optimal
no-review selection if and only if
\begin{equation}
    \mathcal I_q(x_q)>\lambda_{\mathrm R}.
    \tag{A9}
\end{equation}
At equality the two decisions tie.

\paragraph{Proof.}
For every fixed $a$ and observation $Y_q$,
$\max_{a'}Q_q(a';x_q,Y_q)\geq Q_q(a;x_q,Y_q)$. Taking conditional
expectations and maximizing over $a$ gives
$V_q^{\mathrm R,gross}\geq V_q^{\mathrm N}$ at $x_q$.
Moreover,
\[
    V_q^{\mathrm R}(x_q)-V_q^{\mathrm N}(x_q)
    =\mathcal I_q(x_q)-\lambda_{\mathrm R},
\]
which proves the criterion and the equality case.
\hfill$\square$

The proposition compares optimal decision rules under a specified observation
model. A noisy Reviewer is permitted because its noise is included in the
law of $Y_q$. However, a heuristic Scheduler need not attain either maximum:
a rollout using its chosen action measures that policy's value, not
necessarily the value of information in Eq.~\ref{eq:app_voi}.

\subsection{Dual Residual Calibration}

At a gate-eligible checkpoint, assume $\mathcal A_q$ is nonempty and every
active score is available. Define
\begin{equation}
    s_q=\max_{m\in\mathcal A_q}s_{m,q}.
    \tag{A10}
\end{equation}
The certificate does not assign a score of zero to an unobserved branch or an
empty active set. Such cases require the implementation's explicit
no-active-action or mandatory-review rule and are outside this certificate.

\paragraph{Assumption A2 (Monotone dual calibration).}
There exist non-decreasing functions $\phi_{\mathrm D},\phi_{\mathrm R}$
and nonnegative errors $\varepsilon_{\mathrm D},\varepsilon_{\mathrm R}$
such that, at the checkpoint states where the certificate is applied,
\begin{align}
    \Delta U_{m,q}(1)
    &\leq\phi_{\mathrm D}(s_{m,q})+\varepsilon_{\mathrm D}
    \quad\text{for every active }m,
    \tag{A11}
    \label{eq:app_compute_calibration}\\
    \mathcal I_q(x_q)
    &\leq\phi_{\mathrm R}(s_q)+\varepsilon_{\mathrm R}.
    \tag{A12}
    \label{eq:app_review_calibration}
\end{align}
These are upper-bound assumptions on the target utilities, not consequences
of a small diffusion residual alone. In particular, agreement of two
incorrect predictions does not establish semantic correctness.

Let $\mathcal T\subset[0,\infty)$ be a finite calibration grid. Define
\begin{align}
    \tau_{\mathrm D}
    &=\max\{s\in\mathcal T:
    \phi_{\mathrm D}(s)+\varepsilon_{\mathrm D}\leq\lambda_{\mathrm D}\},
    \tag{A13}
    \label{eq:app_compute_threshold}\\
    \tau_{\mathrm R}
    &=\max\{s\in\mathcal T:
    \phi_{\mathrm R}(s)+\varepsilon_{\mathrm R}\leq\lambda_{\mathrm R}\},
    \tag{A14}
    \label{eq:app_review_threshold}\\
    \tau_0&=\min(\tau_{\mathrm D},\tau_{\mathrm R}).
    \tag{A15}
    \label{eq:app_joint_threshold}
\end{align}
Both feasible sets are assumed nonempty. Otherwise the certified bypass is
disabled rather than assigning an uncertified default threshold. Because the
grid is finite, each selected maximum is feasible. The score of a test
checkpoint need not belong to the grid: monotonicity extends feasibility to
all smaller scores, conditional on Assumption~A2 at that checkpoint.

\paragraph{Lemma A1 (Conservative max aggregation).}
If $s_q\leq\tau_0$, then $s_{m,q}\leq\tau_0$ for every active group and
\begin{equation}
    \Delta U_{m,q}(1)\leq\lambda_{\mathrm D}
    \quad\text{for every }m\in\mathcal A_q.
    \tag{A16}
\end{equation}

\paragraph{Proof.}
Since $s_{m,q}\leq s_q\leq\tau_0\leq\tau_{\mathrm D}$, Assumption~A2,
monotonicity, and feasibility of the selected grid point give
\[
    \Delta U_{m,q}(1)
    \leq\phi_{\mathrm D}(s_{m,q})+\varepsilon_{\mathrm D}
    \leq\phi_{\mathrm D}(\tau_{\mathrm D})+\varepsilon_{\mathrm D}
    \leq\lambda_{\mathrm D}.
\]
No continuity assumption or attainment of a supremum is needed.
\hfill$\square$

\subsection{Proof of the Dual-Certificate Theorem}

\paragraph{Theorem A1 (Dual-certificate trigger).}
Under Assumptions~A1--A2, at a gate-eligible checkpoint with
$s_q\leq\tau_0$: (i) zero additional evaluations are optimal for each local
regional objective $J_{m,q}^{\mathrm D}$; and (ii) the best
review-conditioned decision after acquisition cost is no better than the
best no-review decision, $V_q^{\mathrm R}(x_q)\leq V_q^{\mathrm N}(x_q)$.

\paragraph{Proof.}
Lemma~A1 gives $\Delta U_{m,q}(1)\leq\lambda_{\mathrm D}$ for each active
group. Corollary~A1 therefore implies
$0\in\operatorname*{arg\,max}_k J_{m,q}^{\mathrm D}(k)$; it does not assert
that the largest optimizer $K_{m,q}^*$ equals zero in a tie.
For the second conclusion,
\[
    \mathcal I_q(x_q)
    \leq\phi_{\mathrm R}(s_q)+\varepsilon_{\mathrm R}
    \leq\phi_{\mathrm R}(\tau_{\mathrm R})+\varepsilon_{\mathrm R}
    \leq\lambda_{\mathrm R}.
\]
Proposition~A2 then gives
$V_q^{\mathrm R}(x_q)-V_q^{\mathrm N}(x_q)
=\mathcal I_q(x_q)-\lambda_{\mathrm R}\leq0$.
\hfill$\square$

The theorem makes two local comparisons. It does not identify semantic
success, validate high-score corrective actions, or show that stopping all
interacting branches maximizes the joint schedule value. The latter requires
joint action-value consistency, stated below. The high-score region lacks the
certificate and is inspected semantically; a high score is not itself a
certificate that review will pay for its cost.

\subsection{Review-Frequency Consequence}

First fix a protocol in which each candidate checkpoint is visited once and
its mandatory flag is fixed. Let $\mathcal C_{\mathrm{gate}}$ be the
non-mandatory candidates and $N_{\mathrm{mandatory}}$ the mandatory count.
For scores generated under a specified policy $\pi_\tau$, set
$Z_q(\tau)=\mathbf 1\{s_q^{\pi_\tau}>\tau\}$. Then
\begin{align}
    N_{\mathrm{rev}}(\tau)
    &=N_{\mathrm{mandatory}}+
      \sum_{q\in\mathcal C_{\mathrm{gate}}}Z_q(\tau),\notag\\
    \mathbb E_{\pi_\tau}[N_{\mathrm{rev}}(\tau)]
    &=N_{\mathrm{mandatory}}+
      \sum_{q\in\mathcal C_{\mathrm{gate}}}
      \Pr_{\pi_\tau}(s_q^{\pi_\tau}>\tau).
    \tag{A17}
    \label{eq:app_review_count}
\end{align}
This identity uses only linearity of expectation. Residuals at different
checkpoints need not be independent.

\paragraph{Corollary A2 (Expected review saving).}
Relative to the review-all count
$N_{\mathrm{periodic}}=N_{\mathrm{mandatory}}+|\mathcal C_{\mathrm{gate}}|$
on the same fixed candidate protocol,
\begin{equation}
    N_{\mathrm{periodic}}-
    \mathbb E_{\pi_{\tau_0}}[N_{\mathrm{rev}}(\tau_0)]
    =\sum_{q\in\mathcal C_{\mathrm{gate}}}
      \Pr_{\pi_{\tau_0}}(s_q^{\pi_{\tau_0}}\leq\tau_0).
    \tag{A18}
    \label{eq:app_review_saving}
\end{equation}
Multiplication by a constant $\lambda_{\mathrm R}$ gives the saving in the
review-count term of the objective, not necessarily the full runtime saving.

\paragraph{Proof.}
Subtract Eq.~\ref{eq:app_review_count} from the fixed review-all count and
use $1-\Pr(s_q>\tau_0)=\Pr(s_q\leq\tau_0)$ at each candidate.
\hfill$\square$

If stopping, mandatory flags, or rollback changes which checkpoints are
visited, count visits rather than distinct diffusion indices. For a random
finite visit set $\mathcal V_\pi$, the general identity is
\[
    \mathbb E_\pi[N_{\mathrm{rev}}]
    =\mathbb E_\pi\!\left[
        \sum_{v\in\mathcal V_\pi}
        \bigl(B_v+(1-B_v)Z_v\bigr)\right],
\]
where $B_v$ marks a mandatory review and $Z_v$ a triggered one. Comparing
policies with different visit sets requires this expression, not a shared
constant $N_{\mathrm{periodic}}$.

\subsection{Threshold Scaling and the Sensitivity Parameter}

DIFFSCHED uses
\begin{equation}
    \tau_\beta=\beta\tau_0,\qquad\beta>0.
    \tag{A19}
\end{equation}

\paragraph{Corollary A3 (Certified and aggressive regimes).}
At a state satisfying Assumptions~A1--A2, every bypass under
$0<\beta\leq1$ lies within the default certified region. On a common
sequence of scores $\{s_q\}$, candidate visits, and mandatory flags, define
$N_{\mathrm{rev}}^{\mathrm{replay}}(\beta)
=N_{\mathrm{mandatory}}+
\sum_{q\in\mathcal C_{\mathrm{gate}}}\mathbf1\{s_q>\beta\tau_0\}$.
For $\beta_1\leq\beta_2$,
\begin{equation}
    N_{\mathrm{rev}}^{\mathrm{replay}}(\beta_2)
    \leq N_{\mathrm{rev}}^{\mathrm{replay}}(\beta_1),
    \tag{A20}
    \label{eq:app_replay_monotonicity}
\end{equation}
so the inequality also holds in expectation under any common score law.
For $\beta>1$, scores in $(\tau_0,\beta\tau_0]$ are not covered by the
default certificate. This additional interval is empty when $\tau_0=0$.

\paragraph{Proof.}
For $0<\beta\leq1$, $s_q\leq\beta\tau_0$ implies $s_q\leq\tau_0$
because $\tau_0\geq0$. For common scores and $\beta_1\leq\beta_2$,
$\{s_q>\beta_2\tau_0\}\subseteq\{s_q>\beta_1\tau_0\}$ pointwise.
Summing the corresponding indicators proves Eq.~\ref{eq:app_replay_monotonicity};
expectations preserve the inequality.
\hfill$\square$

The common-score qualification is necessary. In fresh closed-loop runs,
$\Pr_{\pi_{\beta}}(s_q^{\pi_{\beta}}>\beta\tau_0)$ depends on both the
threshold and the trajectory induced by previous decisions. For example,
let $\tau_0=1$ and consider three non-mandatory checkpoints. With
$\beta_1=0.5$, a score $0.75$ at the first checkpoint triggers a correction
that makes the remaining scores zero, giving one review. With $\beta_2=1$,
the first review is skipped and the remaining scores may both become $2$,
giving two reviews. Thus the gate's nested acceptance sets alone do not prove
monotone online review counts. Online counts, latency, and final quality must
be evaluated empirically; a non-monotone GM curve does not contradict the
replay result.

\subsection{Finite-Horizon Composition}

A local coordinate certificate does not automatically extend to a joint
schedule. For example, a two-branch net objective can satisfy
$G(0,0)=0$, $G(1,0)=G(0,1)=-1$, and $G(1,1)=1$.
Stopping each branch is optimal when the other is stopped, yet their joint
continuation is better. This example satisfies one-step coordinate
``diminishing returns'' but contains a cross-branch complementarity.
The following assumption makes explicit what is needed to exclude this gap.

Let the policy objective be
\begin{equation}
    \mathcal J(\pi)=\mathbb E_\pi\!\left[
        F(x_{\mathrm{term}})
        -\lambda_{\mathrm D}N_{\mathrm D}
        -\lambda_{\mathrm R}N_{\mathrm R}
        -C_{\mathrm{other}}\right].
    \tag{A21}
    \label{eq:app_global_objective}
\end{equation}
Here $F$ is bounded terminal semantic utility; $N_{\mathrm D}$ counts the
regional evaluations charged at $\lambda_{\mathrm D}$; $N_{\mathrm R}$
counts semantic reviews; and $C_{\mathrm{other}}$ contains policy-dependent
costs not already charged, including auxiliary controls, extra observation
work, or replayed global steps. Common fixed costs can be omitted. Every cost
is expressed in the same objective units and is counted exactly once.

\paragraph{Assumption A3 (Bellman-consistent calibration).}
The comparison has a finite decision horizon, finite feasible action sets,
and integrable costs. Checkpoint information is sufficient for the conditional
action values, and all compared actions use the same subsequent policy when
their values are evaluated. Assumptions~A1--A2 hold with these continuation
values on each state at which a replacement is made.

Write a no-review action as $(b,\mathbf k)$, where $\mathbf k$ counts
continuations of the current active regional interventions and $b$ contains
the remaining choices. Its expected net value is
$G_q(b,\mathbf k;x_q)=
\mathbb E[Q_q((b,\mathbf k);x_q,Y_q)\mid x_q]$.
Removing the current continuations is feasible, and the following sufficient
joint condition holds for every feasible $(b,\mathbf k)$:
\[
    G_q(b,\mathbf k;x_q)-G_q(b,\mathbf0;x_q)
    \leq\sum_{m\in\mathcal A_q}
        \left[J_{m,q}^{\mathrm D}(k_m)-J_{m,q}^{\mathrm D}(0)\right].
\]
Exact separability is one sufficient case, but the displayed upper bound is
all that is needed. At a certified state it implies that an optimal
no-review action exists with $\mathbf k=\mathbf0$. The replacement selects
such an optimizer. Costs of obtaining the common checkpoint information,
including its score, are included identically in the comparison; any extra
cost introduced solely by the replacement must be deducted from its gain.

The finite-horizon assumption is immediate for forward sampling without
rollback. With rollback, it requires a finite unrolling of chronological
checkpoint visits, for example under a finite rollback limit. The state must
include the current diffusion index, cache, and remaining rollback allowance.
A finite number of diffusion steps alone does not rule out infinitely many
rollbacks. These are conditions on the theorem, not an imposed matched
experimental computation budget.

\paragraph{Theorem A2 (Sequential composition of certified decisions).}
Let $\pi^{(0)}$ be a finite reference policy satisfying Assumptions~A1--A3.
At each replacement, keep later decisions fixed, recompute the corresponding
conditional values, and replace a certified checkpoint decision by an optimal
no-review action with zero continuation of the current regional branches.
Making these replacements in backward decision order yields
\begin{equation}
    \mathcal J(\pi^{(L)})\geq\mathcal J(\pi^{(L-1)})
    \geq\cdots\geq\mathcal J(\pi^{(0)}).
    \tag{A22}
    \label{eq:app_policy_improvement}
\end{equation}
This is a conditional policy-improvement statement, not global optimality of
the practical Scheduler.

\paragraph{Proof.}
Fix one replacement and condition on the reached checkpoint information
$x_q$. By Theorem~A1, every term
$J_{m,q}^{\mathrm D}(k_m)-J_{m,q}^{\mathrm D}(0)$ is nonpositive.
The joint condition in A3 therefore gives
$G_q(b,\mathbf k;x_q)\leq G_q(b,\mathbf0;x_q)$ for every feasible choice.
Consequently,
\[
    \max_b G_q(b,\mathbf0;x_q)
    =\max_{b,\mathbf k}G_q(b,\mathbf k;x_q)
    =V_q^{\mathrm N}(x_q).
\]
For a reference no-review action, its conditional value is at most
$V_q^{\mathrm N}(x_q)$. For any reference review-conditioned action rule,
its value after review cost is at most $V_q^{\mathrm R}(x_q)$, which is no
greater than $V_q^{\mathrm N}(x_q)$ by Theorem~A1. Thus the replacement
weakly improves conditional value whether or not the reference would review.

The two policies agree before this decision and use the same continuation
afterward. Their distribution of pre-decision histories is therefore the same.
Applying the law of total expectation to the nonnegative conditional
improvement gives $\mathcal J(\pi^{(i+1)})\geq\mathcal J(\pi^{(i)})$.
Repeating in backward order, with calibration and action values appropriate
to the updated continuation, proves Eq.~\ref{eq:app_policy_improvement}.
\hfill$\square$

\paragraph{Corollary A4.}
Strict improvement follows if, on a set of reached checkpoint histories of
positive probability, either the reference acquires review with
$\mathcal I_q(x_q)<\lambda_{\mathrm R}$, or it takes a no-review action
continuing a branch with $\Delta U_{m,q}(1)<\lambda_{\mathrm D}$.
All other replacements must weakly improve conditional value and satisfy A3.
In the second case, A1 makes the corresponding nonzero continuation term
strictly negative, and the joint bound makes its removal strictly beneficial.
Taking expectations of a nonnegative improvement that is positive on such a
set gives $\mathcal J(\pi^{(L)})>\mathcal J(\pi^{(0)})$.

\paragraph{Approximate decisions and additional gating cost.}
If the implemented stop-and-bypass action is at most $\eta_q(x_q)$ below
$V_q^{\mathrm N}(x_q)$, its comparison with the reference can lose up to
$\eta_q(x_q)$. Any extra sensing/gating cost $g_q^{\mathrm{extra}}(x_q)$
not shared by the reference must also be subtracted. Applying the same
one-decision argument gives the relaxed bound
\[
    \mathcal J(\pi^{(L)})\geq\mathcal J(\pi^{(0)})
    -\sum_{i=0}^{L-1}
      \mathbb E_{d_i}\!\left[
        \eta_{q_i}(x_{q_i})+g_{q_i}^{\mathrm{extra}}(x_{q_i})\right],
\]
where $d_i$ is the common distribution of histories reaching the $i$th
replacement under the two policies in that comparison; the summand is zero
when no replacement occurs. This bound still assumes valid local calibration
and joint consistency. It makes explicit why a small residual alone cannot
prove an unconditional improvement of a heuristic implementation.

\subsection{Calibration Procedure}

Calibration must specify the utility whose upper bounds are required. Fix a
bounded terminal score $F$, the requirement/group weights used to define
$U_{m,q}$, the cost coefficients, the admissible action set, and the
continuation policy before collecting calibration rollouts. Use the same
objective in $U_{m,q}$ and $Q_q$; for finite-horizon claims, include every
policy-dependent continuation cost. The supplied formulation does not fix a
numerical choice of these quantities, so none is presumed here.

\paragraph{Regional calibration.}
For a cached pre-review state and group, run paired continuations with zero
and one additional evaluation of the current regional action. Keep the
other actions, evaluation position, and continuation policy fixed, and pair
randomness where possible. Repeated rollouts estimate the difference in
expected utility, $\Delta U_{m,q}(1)$, rather than treating one noisy
outcome difference as its exact value. Retain the resulting score--utility
pairs to fit a non-decreasing envelope. A joint claim additionally needs the
uniform joint bound in A3; coordinate rollouts alone do not verify it.

\paragraph{Review calibration.}
Equation~\ref{eq:app_voi} contains two optimizations. Estimating it requires
conditional action values across the admissible schedules and integration
over possible review observations, with the same continuation and objective.
The current review cost is excluded from the gross information value and is
subtracted only in Eq.~\ref{eq:app_net_review_value}. Separate action-value
estimation or action selection from the rollouts used to evaluate the
selected actions, and account for Monte Carlo error in the maxima. A single
Reviewer--Scheduler rollout compared with a fixed no-review policy instead
estimates an implemented-policy difference; it is not automatically equal to,
or an upper bound on, the optimal information value.

Suppose the conditional value estimates obey
\[
    |\widehat Q_q(a;x_q,y)-Q_q(a;x_q,y)|\leq\eta
    \quad\text{for all relevant }a,y,
\]
and observation expectations are evaluated exactly. Both the maximum and
expectation operators preserve this error bound. Hence
$|\widehat{\mathcal I}_q-\mathcal I_q|\leq2\eta$.
Numerical estimation of the observation expectation adds its own error.
Such uncertainty must be included when using estimated information values to
construct an upper envelope.

\paragraph{Envelope fitting and validation.}
Use separate data for fitting the envelopes, selecting their margins and
thresholds, and auditing the final certificate. Checkpoints from one prompt
or one trajectory are dependent; splitting at the prompt/trajectory level
avoids treating them as independent calibration examples. Select
$\tau_{\mathrm D},\tau_{\mathrm R}$ on the finite feasible grid of
Eqs.~\ref{eq:app_compute_threshold}--\ref{eq:app_review_threshold} and set
$\tau_0$ to their minimum. Report calibration sizes, rollout counts,
$\lambda_{\mathrm D},\lambda_{\mathrm R}$, margins, thresholds, and
out-of-sample violations. Residual distributions can change with the
backbone, threshold policy, and continuation rule; transfer of an envelope
requires validation rather than automatic reuse.

\paragraph{Statistical meaning of a certificate.}
Let $E_{\mathrm D}$ be the event that all active-group compute bounds hold
at a test checkpoint and $E_{\mathrm R}$ the event that its review bound
holds. If, under a stated test-state distribution,
$\Pr(E_{\mathrm D}^c)\leq\delta_{\mathrm D}$ and
$\Pr(E_{\mathrm R}^c)\leq\delta_{\mathrm R}$, the union bound gives
\[
    \Pr\!\left(s_q\leq\tau_0,\,
               E_{\mathrm D}^c\cup E_{\mathrm R}^c\right)
    \leq\delta_{\mathrm D}+\delta_{\mathrm R}.
\]
This is a marginal bound on an uncertified bypass, not a guarantee for every
state or the same error rate conditional on bypass. If
$p_{\mathrm{skip}}=\Pr(s_q\leq\tau_0)>0$, the corresponding conditional
bound is at most
$\min\{1,(\delta_{\mathrm D}+\delta_{\mathrm R})/p_{\mathrm{skip}}\}$.
Individual per-group coverage must be combined across active groups before
it can serve as $E_{\mathrm D}$. Any statistical procedure used to claim
these rates must state its sampling assumptions; empirical envelope fitting
alone supplies no distribution-free pointwise or adaptive-trajectory
coverage. The theorems above remain conditional statements until the required
bounds are justified for the states on which they are used.

\section{Cost Decomposition and Controller Amortization}
\label{app:controller_amortization}

\textbf{DIFFSCHED} can reduce regional computation and semantic-review
workload, but it also adds prompt structuring, gating, preview decoding, and
rescheduling. We characterize when the savings exceed this overhead.
Algorithmic diffusion work, additive resource cost, elapsed diffusion GPU
time, and end-to-end latency are kept distinct. All statements concern the
specified cost metric; none by itself establishes better generation quality.

\paragraph{General cost decomposition.}
Let $\pi_{\mathrm{ref}}$ be a reference execution policy and
$\pi_{\mathrm{ds}}$ the proposed policy. For backbone scale $s$, let
$D_\pi(s)$ and $H_\pi(s)$ be their expected per-image diffusion and controller
costs under the same workload distribution and the same additive unit.
Diffusion cost includes global and regional evaluations, enabled refinement,
and replay caused by rollback. Controller cost includes the remaining
operations without double counting. Define
\begin{equation}
    C_\pi(s)=D_\pi(s)+H_\pi(s).
    \label{eq:general_total_cost}
\end{equation}
The identity can also be used for individual runs with all terms interpreted
consistently as run-level costs. It is not obtained by adding overlapping
wall-clock durations. Write
\begin{equation}
\begin{aligned}
    \Delta D(s)&=D_{\mathrm{ref}}(s)-D_{\mathrm{ds}}(s),\\
    \Delta H(s)&=H_{\mathrm{ds}}(s)-H_{\mathrm{ref}}(s).
\end{aligned}
\label{eq:cost_differences}
\end{equation}
The reference may have its own planning and control overhead; neither
$H_{\mathrm{ref}}=0$ nor $\Delta D\geq0$ is assumed.

\paragraph{Theorem 2 (Controller amortization).}
Under Eq.~\ref{eq:general_total_cost}, \textbf{DIFFSCHED} has lower expected
additive inference cost exactly when
\begin{equation}
    \boxed{\Delta D(s)>\Delta H(s).}
    \label{eq:general_amortization}
\end{equation}
Equivalently, the amortization margin
\begin{equation}
    M(s)=\Delta D(s)-\Delta H(s)
    \label{eq:amortization_margin}
\end{equation}
is positive. This is an accounting identity: equality gives equal cost, and
no optimality of the scheduler or quality guarantee is implied.

\paragraph{Proof.}
Subtracting Eq.~\ref{eq:general_total_cost} for the two policies gives
$C_{\mathrm{ref}}(s)-C_{\mathrm{ds}}(s)
=\Delta D(s)-\Delta H(s)=M(s)$.
The strict inequality follows exactly when this difference is positive.
\hfill$\square$

\paragraph{Corollary 2.1 (Denoiser-equivalent special case).}
Assume that the only difference in diffusion cost is
$\Delta N=N_{\mathrm{ref}}-N_{\mathrm{ds}}>0$ equivalent evaluations, each
with the same additive cost $c_D(s)>0$, so that
$\Delta D(s)=\Delta N\,c_D(s)$. This is an additional cost model, not an
identity for arbitrary regional batching, resolutions, or backward passes.
If $\Delta H(s)=H(s)$, then
\begin{equation}
    \boxed{\Delta N\,c_D(s)>H(s)}
    \label{eq:nfe_amortization}
\end{equation}
is equivalent to lower additive cost. With $N_{\mathrm{ref}}>0$, define
\begin{equation}
    \eta=\frac{\Delta N}{N_{\mathrm{ref}}},\qquad
    \rho(s)=\frac{H(s)}{N_{\mathrm{ref}}c_D(s)}.
\end{equation}
The same condition becomes
\begin{equation}
    \boxed{\rho(s)<\eta.}
    \label{eq:normalized_break_even}
\end{equation}
When the per-evaluation cost varies, $\Delta D$ must instead be measured or
computed from the corresponding weighted operations; a raw NFE reduction is
not a wall-clock speedup.

\paragraph{Critical-path latency.}
Operations on different devices or streams may overlap. For each policy,
partition its measured prompt-to-image critical path into diffusion execution
$L_\pi^{\mathrm{diff}}$ and the remaining exposed delay $X_\pi$, including
controller work, communication, and synchronization. These are disjoint
critical-path contributions, not sums of all component runtimes. Then
\begin{equation}
    L_\pi^{\mathrm{e2e}}=L_\pi^{\mathrm{diff}}+X_\pi.
    \label{eq:critical_path_cost}
\end{equation}
This also holds after taking expectations over the same workload.
The exact latency break-even condition is
\begin{equation}
    \boxed{\Delta L_{\mathrm{diff}}>\Delta X,}
    \label{eq:latency_break_even}
\end{equation}
where $\Delta L_{\mathrm{diff}}
=L_{\mathrm{ref}}^{\mathrm{diff}}-L_{\mathrm{ds}}^{\mathrm{diff}}$ and
$\Delta X=X_{\mathrm{ds}}-X_{\mathrm{ref}}$.
Elapsed diffusion GPU time can help diagnose this decomposition, but it need
not equal the diffusion contribution to the critical path. The end-to-end
measurement remains the source of the latency comparison.

\paragraph{Expected overhead under checkpoint gating.}
First consider a finite protocol with common, once-visited candidate sets
$\mathcal C_{\mathrm{mand}}$ and $\mathcal C_{\mathrm{gate}}$.
For the policy $\pi_\tau$ induced by threshold $\tau$, let
$Z_q^\tau=\mathbf1\{s_q^{\pi_\tau}>\tau\}$ at gate-eligible candidates.
Let $g_q^\tau$ be always-incurred checkpoint bookkeeping, including the gate
where evaluated, and let $h_q^\tau$ be the incremental observation cost when
review is requested. The latter includes preview decoding, semantic review,
and review-induced scheduling, excluding work already charged elsewhere.
Mandatory checkpoints can have zero residual-gate cost if they bypass it.
Define
\begin{equation}
\begin{aligned}
    p_q(\tau)&=\Pr_{\pi_\tau}(Z_q^\tau=1),\\
    \bar h_q(\tau)&=
       \mathbb E_{\pi_\tau}[h_q^\tau\mid Z_q^\tau=1].
\end{aligned}
\end{equation}
When $p_q(\tau)=0$, set the product $p_q(\tau)\bar h_q(\tau)$ to zero.
Let $H_0(\tau)$ be mean one-time planning cost,
$G(\tau)=\sum_q\mathbb E_{\pi_\tau}[g_q^\tau]$, and let
$\bar h_q^{\mathrm{mand}}(\tau)$ be the mean mandatory-review cost.
The expected controller cost is
\begin{equation}
\begin{aligned}
    H_{\mathrm{ds}}(\tau)
    &=H_0(\tau)+G(\tau)
      +\sum_{q\in\mathcal C_{\mathrm{mand}}}
             \bar h_q^{\mathrm{mand}}(\tau)\\
    &\quad+\sum_{q\in\mathcal C_{\mathrm{gate}}}
             p_q(\tau)\bar h_q(\tau).
\end{aligned}
\label{eq:expected_trigger_overhead}
\end{equation}
The conditional mean is necessary because review duration and token use may
depend on the state that triggered review. In general
$\mathbb E[Z_qh_q]\neq\mathbb E[Z_q]\mathbb E[h_q]$.

Write $H_{\mathrm{fixed}}(\tau)=H_0(\tau)+G(\tau)+
\sum_{q\in\mathcal C_{\mathrm{mand}}}\bar h_q^{\mathrm{mand}}(\tau)$ and
$\Delta D(\tau)=D_{\mathrm{ref}}-D_{\mathrm{ds}}(\tau)$.
Combining Eqs.~\ref{eq:general_amortization} and
\ref{eq:expected_trigger_overhead} gives
\begin{equation}
    \sum_{q\in\mathcal C_{\mathrm{gate}}}
       p_q(\tau)\bar h_q(\tau)
    <\Delta D(\tau)-H_{\mathrm{fixed}}(\tau)+H_{\mathrm{ref}}.
    \label{eq:review_budget_condition}
\end{equation}
This is a break-even relation among expected measured costs, not a hard
inference budget or a guarantee that increasing the threshold lowers total
cost. The threshold can change both the visited states and later diffusion
work.

If all gate-eligible conditional mean review costs equal a common
$\bar h(\tau)>0$ and $Q_g=|\mathcal C_{\mathrm{gate}}|>0$, define
$\bar p(\tau)=Q_g^{-1}\sum_qp_q(\tau)$. The condition becomes
\begin{equation}
    \boxed{
    \bar p(\tau)<
    \frac{\Delta D(\tau)-H_{\mathrm{fixed}}(\tau)+H_{\mathrm{ref}}}
         {Q_g\bar h(\tau)}.}
    \label{eq:review_rate_threshold}
\end{equation}
It is exact under equal conditional costs and approximate when those costs
are only approximately equal. The right-hand side also depends on the
policy. If it is nonpositive, no nonnegative review rate satisfies the strict
condition. If $Q_g=0$, use Eq.~\ref{eq:general_amortization} directly.

For policies with random, skipped, or repeated checkpoint visits, the general
accounting expression is
\[
    H_\pi=\mathbb E_\pi\!\left[
      H_{0,\pi}^{\mathrm{run}}+
      \sum_{v\in\mathcal V_\pi}(g_v+Z_vh_v)\right],
\]
where $Z_v=1$ includes mandatory reviews and $\mathcal V_\pi$ contains every
actual visit, including rollback replays. Applying a common fixed-set formula
to policies with different visit counts would omit part of the cost.

\paragraph{Corollary 2.2 (Benefit of triggering over periodic review).}
Compare a periodic-review policy and a triggered policy on a common fixed
candidate protocol. All quantities below are expected additive costs.
Let $H_\pi^{\mathrm{base}}$ include planning, mandatory observations, and
other controller work excluding the extra gate and gate-eligible reviews.
Let $G$ be the extra gate cost paid by the triggered policy, $p_q$ its review
probability, and $\bar h_q^{\mathrm{per}}$ and
$\bar h_q^{\mathrm{trig}}$ the respective per-review means, with the latter
conditioned on review. Then
\begin{equation}
\begin{aligned}
    C_{\mathrm{per}}-C_{\mathrm{trig}}
    &=\underbrace{D_{\mathrm{per}}-D_{\mathrm{trig}}}
                       _{\text{diffusion-cost difference}}\\
    &\quad+\underbrace{\sum_{q\in\mathcal C_{\mathrm{gate}}}
                  (1-p_q)\bar h_q^{\mathrm{per}}}
                       _{\text{skipped-review reference cost}}
          -G+\Xi,
\end{aligned}
\label{eq:trigger_gain_decomposition}
\end{equation}
where
\[
    \Xi=H_{\mathrm{per}}^{\mathrm{base}}
       -H_{\mathrm{trig}}^{\mathrm{base}}
       +\sum_{q\in\mathcal C_{\mathrm{gate}}}
          p_q(\bar h_q^{\mathrm{per}}-\bar h_q^{\mathrm{trig}}).
\]
If base costs and per-review costs are shared, $\Xi=0$, recovering the
three-term decomposition into diffusion savings, skipped-review savings, and
gate overhead. Otherwise the correction cannot be discarded.

\paragraph{Proof.}
Subtract
$C_{\mathrm{trig}}=D_{\mathrm{trig}}+H_{\mathrm{trig}}^{\mathrm{base}}
+G+\sum_qp_q\bar h_q^{\mathrm{trig}}$
from
$C_{\mathrm{per}}=D_{\mathrm{per}}+H_{\mathrm{per}}^{\mathrm{base}}
+\sum_q\bar h_q^{\mathrm{per}}$.
At each gate-eligible candidate, add and subtract
$p_q\bar h_q^{\mathrm{per}}$ to obtain
Eq.~\ref{eq:trigger_gain_decomposition}.
\hfill$\square$

Thus triggering reduces additive cost exactly when the right-hand side is
positive. Neither its diffusion-cost term nor $\Xi$ has a predetermined
sign. The identity maps to the ablation only after the two variants use
consistent workloads and cost definitions. For differing visit protocols,
subtract the general visit-sum expressions instead. The common-score
monotonicity in Appendix~\ref{app:trigger_theory} does not establish a
monotone end-to-end cost curve across fresh closed-loop runs.

\paragraph{Backbone scaling.}
For $\Delta H(s)>0$, define
\begin{equation}
    A(s)=\frac{\Delta D(s)}{\Delta H(s)}.
    \label{eq:amortization_ratio}
\end{equation}
The additive-cost advantage holds exactly when $A(s)>1$.
For the following logarithmic comparison, additionally assume
$\Delta D(s)>0$ and that both differences are differentiable functions of a
continuous scale parameter. Then
\begin{equation}
    \frac{d\log A(s)}{ds}
    =\frac{d\log\Delta D(s)}{ds}
     -\frac{d\log\Delta H(s)}{ds}.
    \label{eq:amortization_elasticity}
\end{equation}
The amortization ratio increases when
\begin{equation}
    \boxed{
    \frac{d\log\Delta D(s)}{ds}>
    \frac{d\log\Delta H(s)}{ds}.}
    \label{eq:general_scaling_condition}
\end{equation}
An increasing ratio need not yet exceed one and need not imply that the
absolute cost margin increases. For a discrete set of model sizes, this is a
comparative-statics model rather than a differentiability claim about the
measured checkpoints.

Under the fixed-trace model
$\Delta D(s)=\Delta N\,c_D(s)$ with constant $\Delta N>0$, the condition
reduces to $c_D'(s)/c_D(s)>\Delta H'(s)/\Delta H(s)$.
If additionally $\Delta H(s)=H>0$ is constant, the exact per-evaluation
break-even value is
\begin{equation}
    c_D^*=\frac{H}{\Delta N}.
    \label{eq:denoiser_break_even}
\end{equation}
If these quantities are only approximately constant, this is an approximation.
Changing the backbone can change residuals, allocations, and review cost, so
those quantities must be measured rather than assumed invariant.

\paragraph{Measurement protocol.}
\emph{Denoising NFE} counts backbone evaluations, including repeated
regional calls and any replay. Its implementation must state how batched
regional predictions and classifier-free guidance are counted; batched
forward calls and logical per-condition evaluations are not interchangeable.
Different resolutions or extra backward computation can also change cost
without a proportional change in raw NFE.

\emph{Diffusion GPU Time (s)} measures elapsed device execution for diffusion
segments using CUDA events, with the completion event synchronized before
reading the elapsed time. Overlapping streams must be joined or timed over
their enclosing diffusion interval rather than added as independent elapsed
times. Controller-only gaps between diffusion segments are not labeled as
diffusion execution. This is elapsed GPU time on the measured device, not
aggregate GPU-seconds across devices.

\emph{End-to-End Wall Time (s)} is measured from receipt of the prompt to
delivery of the final image, including structuring, preview decoding,
semantic-agent inference, scheduling, communication, synchronization, and
diffusion. Synchronize pending device work at measurement boundaries; do not
sum overlapping component timers to estimate this latency. Additional
synchronization solely for fine-grained logging should not change the
execution policy being benchmarked.

Controlled timing comparisons use the same hardware, precision, resolution,
batch size, sampler, and software configuration. Warm-up is excluded and
repeated runs are aggregated. Gate/dispatch cost and state-dependent review
costs are logged separately to evaluate
Eq.~\ref{eq:trigger_gain_decomposition}. Reviewer tokens remain a workload
diagnostic, not a hardware-independent latency proxy. Calibration rollouts
are offline costs and must be disclosed separately from online per-image
inference; they are not silently included in or excluded from only one
baseline's runtime.


\section{Additional Experiments}
\label{sec:appendix_experiments}


\subsection{Additional Qualitative Analysis}
\label{sec:additional_qualitative}

Aggregate scores do not reveal how regional scheduling affects individual
compositional requirements. We therefore compare the frozen backbone,
uniform regional control, and \textbf{DIFFSCHED} on relation-heavy prompts
that combine object identity, attributes, and spatial or interaction
constraints. These cases are aligned with the relation-oriented evaluation
settings used in compositional benchmarks such as T2I-CompBench++
~\citep{huang2025t2icompbenchpp}.

\begin{figure}[t]
    \centering
    \includegraphics[width=\linewidth]{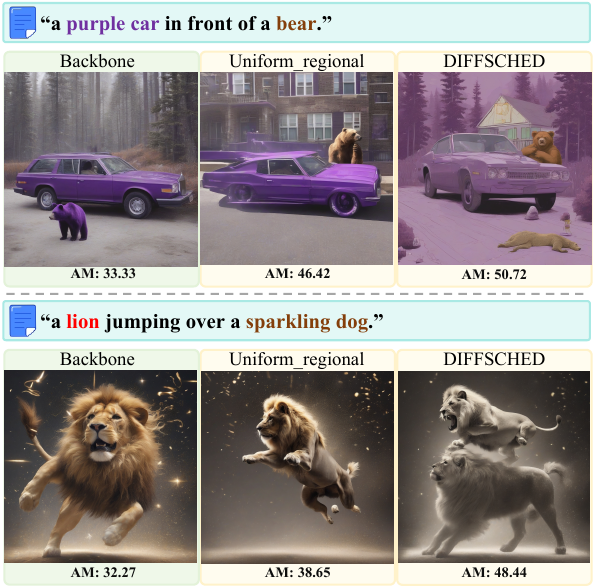}
    \caption{
    Additional qualitative comparison.
    Uniform regional control improves prompt adherence over the backbone,
    while \textbf{DIFFSCHED} better preserves the requested relations and
    achieves the highest AM in both examples.
    }
    \label{fig:qualitative_app}
\end{figure}

As shown in Fig.~\ref{fig:qualitative_app}, uniform regional control generally
improves compositional fidelity over the backbone, but applying regional
computation uniformly does not fully resolve the remaining relation errors.
For ``a purple car in front of a bear,'' AM increases from 33.33 for the
backbone to 46.42 with uniform regional control and 50.72 with
\textbf{DIFFSCHED}. For ``a lion jumping over a sparkling dog,'' the
corresponding scores are 32.27, 38.65, and 48.44.

The examples illustrate the role of adaptive scheduling beyond simply adding
more regional computation. Uniform regional control applies the same type of
intervention regardless of how the intermediate composition evolves, whereas
\textbf{DIFFSCHED} can stop resolved regional actions and retain or strengthen
control for requirements that remain difficult. The resulting improvement is
most visible in the spatial and interaction relations, while the requested
objects and attributes are largely preserved. These examples complement the
aggregate results by showing that the gain comes from adapting \emph{where}
and \emph{when} regional computation is used, rather than from uniformly
increasing regional denoising.

\subsection{Qualitative Generalization on Stable Diffusion 3.5}
\label{sec:sd35_ras_qualitative}

We further examine whether requirement-level scheduling transfers to a
different diffusion backbone using Stable Diffusion~3.5 Medium
(SD3.5-M)~\citep{stabilityai2024sd35,esser2024scaling}.
We compare \textbf{DIFFSCHED} with Region-Adaptive Sampling
(RAS)~\citep{liu2026ras} under the same SD3.5 backbone and generation
configuration. RAS is a training-free spatially adaptive sampling method that
allocates computation according to model-side regional focus and reuses cached
predictions outside the selected regions. In contrast, \textbf{DIFFSCHED}
associates regional computation with explicit prompt requirements and revises
the allocation using diffusion-side residuals and selective semantic feedback.
The comparison therefore examines whether model-side spatial importance alone
provides the same information as the status of explicit compositional
requirements.

\begin{figure*}[t]
    \centering
    \includegraphics[width=1\textwidth]{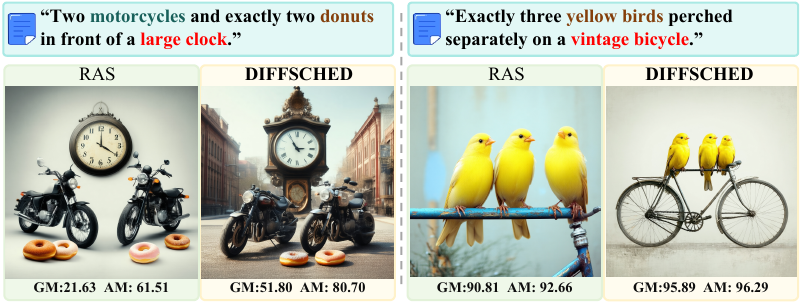}
    \caption{
    Qualitative comparison between RAS~\citep{liu2026ras} and
    \textbf{DIFFSCHED} on Stable Diffusion~3.5 Medium.
    \textbf{DIFFSCHED} better preserves the counting and relational
    requirements in the shown examples while using fewer denoiser evaluations.
    GM and AM denote the corresponding Soft-TIFA scores.
    }
    \label{fig:sd35_ras_qualitative}
\end{figure*}

Fig.~\ref{fig:sd35_ras_qualitative} shows two representative compositional
prompts. For
``two motorcycles and exactly two donuts in front of a large clock,''
RAS preserves the major object categories but is less accurate in the joint
counting and spatial composition, obtaining 21.63 GM and 61.51 AM.
\textbf{DIFFSCHED} more clearly preserves the requested counts together with
the motorcycle--donut--clock configuration, increasing the scores to
51.80 GM and 80.70 AM. This case is informative because the difficult
requirement is not simply associated with a visually salient region: it
combines exact numeracy with a relation among several objects.

For
``exactly three yellow birds perched separately on a vintage bicycle,''
both methods recover the requested three yellow birds. RAS reaches
90.81 GM and 92.66 AM, but the birds are primarily organized around a generic
perch and the requested bicycle relation is less clearly realized.
\textbf{DIFFSCHED} preserves the count while more directly grounding the birds
on the bicycle, reaching 95.89 GM and 96.29 AM. Thus, even when object
presence and numeracy are largely correct, requirement-level scheduling can
still help preserve the relation that connects those objects to the rest of
the scene.

The comparison also exposes the difference between the scheduling signals.
RAS allocates computation according to model-side spatial focus and temporal
persistence~\citep{liu2026ras}. Such signals are effective for identifying
regions that merit additional backbone computation, but spatial activity does
not directly indicate whether a requested count, attribute, or relation has
already been satisfied. \textbf{DIFFSCHED} instead assigns computation to
semantic groups derived from the prompt and can reconsider those assignments
from intermediate generation evidence. Consequently, a visually prominent
region need not continue receiving extra regional computation after its
requirement is sufficiently resolved, while a visually simple but unresolved
relation can retain targeted intervention.

Together, these examples provide two complementary observations.
First, the scheduling mechanism remains applicable when moving from the SDXL
backbone used in the main experiments to the transformer-based SD3.5-M (MMDiT-X)
backbone. Second, explicit requirement status provides information
complementary to the model-side spatial focus used by RAS. These observations
support the broader motivation for combining adaptive diffusion computation
with requirement-level semantic feedback.


\subsection{Additional Experimental Evidence}
\label{app:additional_experimental_evidence}

We provide additional evidence for the scheduling results in the main paper.
The appendix focuses on four points: controlled allocation rules, a larger
cost audit, category-level compositional behavior, and Trigger sensitivity. We
also include a qualitative SD3.5 comparison with RAS to check whether the
same scheduling idea remains useful beyond the SDXL setting used for the main
controlled experiments.

\paragraph{Protocol and cost accounting.}
The controlled GenEval~2 study uses a frozen 50-prompt subset with seed~42.
All internal variants share the SDXL backbone, 20 global denoising steps,
resolution, sampler, initial noise, prompt set, semantic supports, and logging
code. The T2I-CompBench++ study uses five official prompts from each reported
category and three paired seeds, giving 15 images per method and category.
These results are subset measurements rather than the full benchmark.

We count denoiser-equivalent evaluations (NFE) across global denoising,
regional denoising, and BoxDiff probes. Diffusion time is measured with
synchronized CUDA events and excludes semantic-agent inference and VAE
decoding. Reviews per image and reviewer tokens describe controller workload.
End-to-end wall time includes planning, preview decoding, semantic review,
scheduling, communication, and diffusion. Because networked semantic-model
latency can vary, reviewer calls and tokens are the more stable controller-side
measure; wall-clock comparisons are interpreted only within a common execution
environment.

\paragraph{Controlled scheduling and component ablations.}
Table~\ref{tab:app_controlled_scheduling} keeps the generation setting fixed
and changes only the scheduling or controller component. Relative to
Region-Size, \textbf{DIFFSCHED} improves GM/AM by 1.55/1.28 points while
reducing NFE from 64.44 to 37.52 (41.8\%) and diffusion time from 10.54 to
6.07\,s (42.4\%). Relative to Visual-Complexity, it improves GM/AM by
1.42/0.48 points while reducing NFE by 56.1\% and diffusion time by 55.6\%.
The w/o Trigger variant obtains a slightly higher GM, but its AM is lower and
it uses more diffusion computation and semantic review. The full method gives
the highest AM among the controlled scheduling variants while avoiding the
largest controller cost.

\begin{table*}[t]
  \centering
  \small
  \setlength{\tabcolsep}{4.2pt}
  
  \resizebox{\textwidth}{!}{%
  \begin{tabular}{lrrrrrrrrrr}
    \toprule
    Method & GM$\uparrow$ & AM$\uparrow$ & 2D$\uparrow$ & Non-sp.$\uparrow$ & Num.$\uparrow$ & Complex$\uparrow$ & NFE$\downarrow$ & Diff. Time (s)$\downarrow$ & Reviews$\downarrow$ & Tokens$\downarrow$ \\
    \midrule
    Region-Size             & 9.153 & 51.830 & 0.311 & \textbf{0.324} & \textbf{0.667} & 0.321 & 64.44 & 10.54 & 0.00 & 0 \\
    Visual-Complexity       & 9.287 & 52.629 & 0.311 & 0.322 & \textbf{0.700} & \textbf{0.331} & 85.38 & 13.67 & 0.00 & 0 \\
    w/o Planning Agent      & 10.316 & 49.079 & 0.103 & 0.320 & 0.567 & 0.311 & \textbf{23.16} & \textbf{3.73} & 1.52 & 5219.9 \\
    w/o Review Agent        & 10.027 & 51.109 & 0.303 & 0.321 & 0.633 & 0.327 & 33.66 & 5.46 & 0.00 & 0 \\
    w/o Trigger             & \textbf{10.782} & 52.467 & 0.296 & \textbf{0.321} & 0.633 & 0.320 & 40.66 & 6.79 & 2.96 & 8914.4 \\
    \textbf{DIFFSCHED}      & 10.708 & \textbf{53.106} & \textbf{0.310} & 0.320 & \textbf{0.667} & \textbf{0.326} & 37.52 & 6.07 & \textbf{1.40} & \textbf{4827.9} \\
    \bottomrule
  \end{tabular}}
  \caption{Controlled scheduling study. GenEval~2 uses the frozen 50-prompt
  subset; T2I-CompBench++ uses five official prompts per category
  and three paired seeds. Lower is better for NFE, diffusion time, reviews,
  and tokens.}
  \label{tab:app_controlled_scheduling}
\end{table*}

The two heuristic schedulers do not use online semantic feedback. In an audit
of 220 generation records, both produced zero review calls, zero preview
decodes, and zero schedule patches, and used the same \texttt{per\_box}
regional executor. Their higher NFE therefore comes from the fixed regional
allocation itself rather than hidden controller work. The ablations separate
this effect from the semantic controller: removing planning reduces compute but
also lowers AM substantially, whereas removing review saves controller cost but
loses the benefit of intermediate visual diagnosis.

\paragraph{Category-level behavior.}
Table~\ref{tab:app_t2i_subset} reports the balanced T2I-CompBench++ subset for
four internal arms. \textbf{DIFFSCHED} obtains the highest complex-composition
score (0.326) while remaining close to the fixed regional baseline on 2D,
non-spatial, and numeracy. The result is consistent with the role of the
scheduler: its main advantage appears when several requirements must be kept
active, stopped, or revisited jointly, rather than when a single primitive can
be handled by a fixed intervention.

\begin{table}[t]
  \centering
  \small
  \begin{tabular}{lrrrr}
    \toprule
    Method & 2D & Non-sp. & Num. & Complex \\
    \midrule
    Dense Backbone   & 0.105 & 0.320 & 0.633 & 0.313 \\
    Uniform Regional & \textbf{0.311} & \textbf{0.323} & \textbf{0.700} & 0.317 \\
    w/o Trigger      & 0.310 & 0.320 & 0.667 & 0.319 \\
    \textbf{DIFFSCHED} & 0.310 & 0.320 & 0.667 & \textbf{0.326} \\
    \bottomrule
  \end{tabular}
  \caption{T2I-CompBench++ balanced official-prompt subset: five prompts per
  category and three paired seeds (15 images per method/category). Uniform
  Regional is an MCCD-style fixed-regional proxy, not a fresh run of the
  external MCCD implementation.}
  \label{tab:app_t2i_subset}
\end{table}

\paragraph{Trigger sensitivity.}
We scale the calibrated threshold as $\tau_\beta=\beta\tau_0$. Across the
50-prompt sensitivity run in Table~\ref{tab:app_trigger_sensitivity}, AM varies
by less than 0.09 points over an eight-fold threshold range and NFE varies by
only 0.34 evaluations. Moving from $\beta=0.25$ to the default $\beta=1$
reduces reviews from 2.50 to 2.06 and reviewer tokens from 5505.7 to 4682.1,
with essentially unchanged AM (52.364 vs. 52.358). The small non-monotonicity
in realized review counts is expected for fresh closed-loop runs: changing an
earlier decision can change the later states and scores. The monotonic
statement in Sec.~\ref{sec:theory} applies to a common replayed score sequence.
Values above one are empirical operating points outside the default
conservative region.

\begin{table}[htp]
  \centering
  \small
  \begin{tabular}{rrrrrr}
    \toprule
    $\beta$ & GM & AM & NFE & Reviews & Tokens \\
    \midrule
    0.25 & \textbf{8.878} & 52.364 & 39.06 & 2.50 & 5505.7 \\
    0.50 & 8.699 & 52.358 & 38.78 & 2.30 & 4902.8 \\
    0.75 & 8.699 & 52.358 & 38.78 & \textbf{2.04} & \textbf{4613.0} \\
    1.00 & 8.699 & 52.358 & 38.78 & 2.06 & 4782.1 \\
    1.25 & 8.726 & \textbf{52.430} & 38.78 & \textbf{2.04} & 4620.0 \\
    1.50 & 8.711 & 52.401 & 38.88 & 2.06 & 4781.3 \\
    2.00 & 8.694 & 52.346 & \textbf{38.72} & 2.06 & 4780.0 \\
    \bottomrule
  \end{tabular}
  \caption{Trigger sensitivity on 50 prompts. $\beta\leq1$ is the conservative
  regime; $\beta>1$ is evaluated empirically.}
  \label{tab:app_trigger_sensitivity}
\end{table}

\section{Pseudocode for DIFFSCHED}
\label{sec:algorithm}

\begin{algorithm}[t]
\caption{\textbf{DIFFSCHED}: Closed-Loop Semantic Computation Scheduling}
\label{alg:diffsched}
\small
\begin{algorithmic}[1]

\Require Prompt $p$; frozen denoiser $\epsilon_\theta$; VAE decoder $\mathcal D$;
checkpoints $\mathcal C=\{c_0,\ldots,c_Q\}$;
allocation set $\mathcal K$; calibrated threshold $\tau_\beta=\beta\tau_0$
\Ensure Generated image $x$

\Statex
\State \textbf{Stage I: Semantic structuring and initial scheduling}
\State $(\mathcal R,\mathcal U,\mathcal M,\mathcal H)
    \gets \Call{SemanticAgents}{p}$
\Comment{requirements, groups, masks, risk/observability}
\State $\mathcal S \gets (\mathcal R,\mathcal U,\mathcal M,\mathcal H)$
\State $\Pi_0 \gets
    \Call{CoordinatorPlan}{\mathcal S,\mathcal K}$
\Comment{initial regional actions}
\State Sample initial latent $z_0$

\Statex
\State \textbf{Stage II: Closed-loop compositional generation}

\For{$q=0,\ldots,Q-1$}
    \State $\mathcal I_q \gets [c_q,c_{q+1})$

    \For{$n \in \mathcal I_q$}
        \State $\epsilon_n^{g}
            \gets \epsilon_\theta(z_n,t_n,c_p)$
        \Comment{global prediction}

        \State $\mathcal A_n
            \gets \Call{ActiveGroups}{\Pi_q,n}$

        \ForAll{$u_m\in\mathcal A_n$}
            \State $\epsilon_n^{m}
                \gets \epsilon_\theta(z_n,t_n,c_m)$
            \State $r_{m,n}
                \gets
                \dfrac{
                \|M_m\odot(\epsilon_n^{m}-\epsilon_n^{g})\|_2
                }{
                \|M_m\odot\epsilon_n^{g}\|_2+\varepsilon
                }$
        \EndFor

        \State $\widetilde{\epsilon}_n
            \gets
            \Call{MaskedFusion}{
                \epsilon_n^{g},
                \{\epsilon_n^{m},M_m,\lambda_m(n)\}_{m\in\mathcal A_n}
            }$

        \State $z_{n+1}
            \gets \Call{SamplerStep}{z_n,t_n,\widetilde{\epsilon}_n}$
    \EndFor

    \If{$q=Q-1$}
        \State \textbf{break}
    \EndIf

    \Statex
    \State \textit{// Checkpoint decision at $c_{q+1}$}
    \State $\mathcal A
        \gets \Call{ReachingGroups}{\Pi_q,c_{q+1}}$

    \If{$\mathcal A=\varnothing$}
        \State $\Pi_{q+1}\gets
            \Call{AdvancePlan}{\mathcal S,\Pi_q}$
        \State \textbf{continue}
    \EndIf

    \ForAll{$u_m\in\mathcal A$}
        \State $(\bar r_{m,q+1},\delta r_{m,q+1})
            \gets \Call{ResidualSummary}{\{r_{m,n}\}}$
        \State $s_{m,q+1}
            \gets
            \bar r_{m,q+1}
            +\gamma[\delta r_{m,q+1}]_+$
    \EndFor
    \State $s_{q+1}\gets
        \max_{m\in\mathcal A}s_{m,q+1}$

    \If{\Call{MandatoryReview}{$\mathcal S,c_{q+1}$}}
        \State $\textsc{review}\gets\textsc{true}$

    \ElsIf{$s_{q+1}\le\tau_\beta$}
        \State $\Pi_{q+1}
            \gets \Call{StopResolved}{\Pi_q,\mathcal A}$
        \Comment{stop continuation; skip review}
        \State $\textsc{review}\gets\textsc{false}$

    \Else
        \State $\textsc{review}\gets\textsc{true}$
    \EndIf

    \If{\textsc{review}}
        \State $\widehat z_0^{(q+1)}
            \gets \Call{CleanEstimate}{z_{c_{q+1}}}$
        \State $\widehat x_{q+1}
            \gets \mathcal D(\widehat z_0^{(q+1)})$

        \State $Y_{q+1}
            \gets
            \Call{ReviewAgent}{
                \widehat x_{q+1},
                \mathcal R,
                \mathcal U
            }$
        \Comment{\textsc{pass}/\textsc{uncertain}/\textsc{fail}}

        \State $\Pi_{q+1}
            \gets
            \Call{Schedule}{
                \mathcal S,
                \Pi_q,
                Y_{q+1},
                \{s_{m,q+1}\}_{m\in\mathcal A}
            }$
        \Comment{stop / continue / strengthen / change}

        \If{\Call{RollbackRequired}{$\Pi_{q+1}$}}
            \State $z_{c_{q+1}}
                \gets \Call{RestoreCachedLatent}{\Pi_{q+1}}$
        \EndIf
    \EndIf

\EndFor

\State $x\gets\mathcal D(z_T)$
\State \Return $x$

\end{algorithmic}
\end{algorithm}

Algorithm~\ref{alg:diffsched} summarizes the complete inference procedure.
Stage I constructs explicit requirements, semantic groups, spatial supports,
and an initial regional schedule. Stage II keeps the global diffusion branch
active while executing only the regional actions selected for the current
interval. At each checkpoint, the regional--global residual provides a cheap
one-sided execution signal. A sufficiently low score terminates the current
regional interventions and bypasses semantic review; otherwise, or at a
mandatory checkpoint, the Review Agent diagnoses the intermediate result and
the Scheduler updates only the next execution interval. The resulting
receding-horizon loop adapts both regional computation and semantic
observation to the evolving generation state.

\end{document}